\documentclass{loxinity}
\usepackage{xspace,multirow,adjustbox,float}
\usepackage[section]{placeins}
\tcbuselibrary{breakable}
\newtcolorbox{promptbox}[1]{breakable,colback=black!2,colframe=black!20,
  colbacktitle=black!5,coltitle=black,boxrule=0.35pt,arc=1pt,
  left=6pt,right=6pt,top=5pt,bottom=5pt,fontupper=\small,
  fonttitle=\small\bfseries,title={#1},before skip=6pt,after skip=8pt,
  before upper={\raggedright\setlength{\parskip}{1.25pt}\setlength{\parindent}{0pt}}}

\newcommand{\titlename}{Loxi-Edit: Real-Time Reference-Guided\\Character Replacement for Live Video Streams}
\newcommand{\modelname}{Loxi-Edit\xspace}
\newcommand{\offlinemodelname}{Loxi-Edit-14B\xspace}
\hypersetup{linktoc=all}
\title[\titlename]{\fontsize{20}{24}\selectfont \titlename}
\reportnote{V1.0 Preview}
\author[*\dag]{Dingcheng Zhen}
\author[*]{Qian Qiao}
\author[*]{Bo Hu}
\author[*]{Tan Yu}
\author[\dag]{Xinsheng Wang}
\contribution[*]{Equal contribution,} \contribution[\dag]{Corresponding authors.}
\tikzset{
  pics/lox-Code/.style={code={
    \node[inner sep=0pt,outer sep=0pt] at (6,6)
      {\includegraphics[width=10pt]{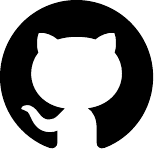}};
  }},
  pics/lox-Weight/.style={code={
    \node[inner sep=0pt,outer sep=0pt] at (6,6)
      {\includegraphics[width=11pt]{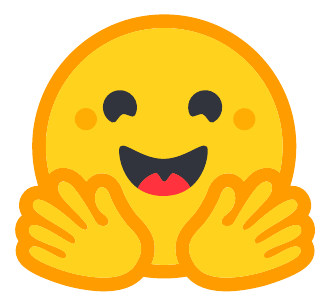}};
  }}
}
\date{December 2026}
\project{\url{https://soul-ailab.github.io/loxi-edit}}
\code{\url{https://github.com/Soul-AILab/Loxi-Edit}}
\weight{\url{https://huggingface.co/Soul-AILab/Loxi-Edit}}
\correspondence{\email{dingchengzhen@soulapp.cn}, \email{wangxinsheng@soulapp.cn}}

\abstract{
    We present \modelname, a 1.3B four-step autoregressive diffusion model that replaces a performer in live video with the character in a single reference image while preserving the motion and scene.
    A key challenge is to faithfully follow the motion of each incoming frame while maintaining consistent character appearance across time, achieving real-time throughput under strict latency constraints.
    With \textbf{Dual-Stream Asymmetric Attention}, each frame query reads only the time-aligned latent from the driving stream. It also attends to the reference image, the first target frame as an attention sink, and a short window of target frames.
    The four denoising steps run in two pipeline stages on separate GPUs. With \textbf{Stage-Local Forcing}, both steps of each stage reuse the cleanest target history already in its local cache. The first step thus reads history one denoising step cleaner than its query without an extra forward pass or a cross-GPU cache transfer.
    Within Stage-Local Forcing, we introduce \textbf{Cross-Timestep Fine-Tuning} to learn this cross-timestep dependency before distillation, by jointly training on two copies of the same target sequence noised at the two timesteps of each stage. We synthesize paired training videos by animating two characters in the same scene using a shared source performance.
    On four RTX PRO 6000 GPUs, \modelname sustains 41 FPS at $480\times832$, with a mean steady-state latency of 397\,ms per frame on a 24 fps input stream. It achieves the highest MLLM-Scores on the short- and long-video benchmarks: 4.397 and 4.372, respectively. In a blind study on 30 selected clips, its first-choice share among the three streaming methods is 64.4\%.
}

\begin{document}
\maketitle
\makeatletter
\global\@topnum\z@
\makeatother
\par\noindent\begin{minipage}{\linewidth}
  \captionsetup{type=figure}
  \centering
  \includegraphics[width=.83\linewidth,trim=0bp 6bp 0bp 20bp,clip]{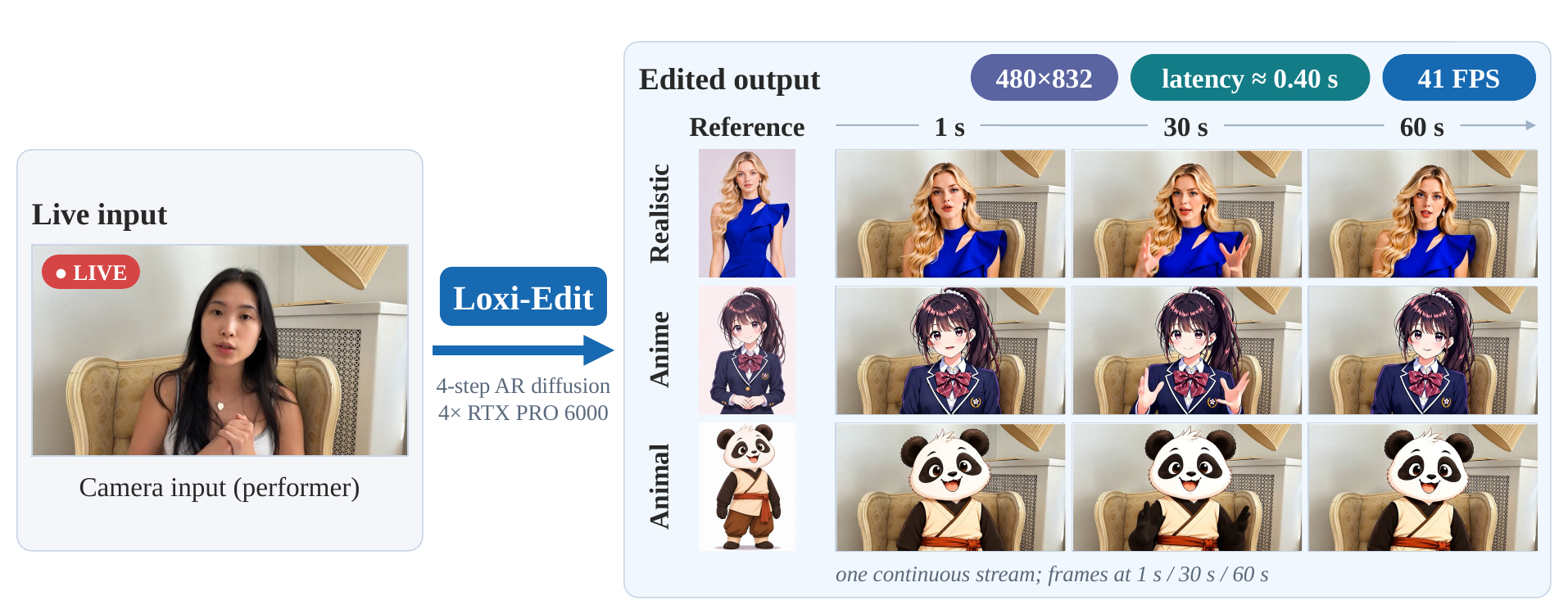}

  \caption{\modelname replaces the performer in a live stream with the character in a single reference image (realistic, anime, and cartoon panda), shown at 1\,s, 30\,s, and 60\,s of one continuous stream. It runs at 41 FPS on four RTX PRO 6000 GPUs with a mean steady-state latency of 397\,ms.}
  \label{fig:teaser}
\end{minipage}\par

\clearpage
\pdfbookmark[1]{\contentsname}{contents}
\begingroup
  \setlength{\parskip}{0pt}
  \tableofcontents
\endgroup
\clearpage

\section{Introduction}\label{sec:intro}

Recorded motion can drive both portrait and full-body animation~\citep{xue2024human}.
CanonSwap~\citep{luo2025canonswap} changes facial identity while preserving the performer's expressions.
In reference-guided video-to-video (RV2V) character replacement, a single image specifies the whole character, including clothing and silhouette, while the video supplies the performance and scene.
The reference may depict a realistic person, an anime character, or an animal. Offline models~\citep{bernini2026,lin2026kiwiedit,chen2026vino,cheng2025wananimate} already perform this replacement, but bidirectional attention and multi-step denoising delay output until the clip is captured and processed.
Live performances, interactive avatars, and real-time content creation need edited frames as the camera captures them (Fig.~\ref{fig:teaser}). The system must follow the performer's body, mouth, and expressions with low, bounded latency, match the reference character, and stay stable over an unbounded stream.

Autoregressive diffusion and forcing methods enable streaming generation~\citep{henschel2024streamingt2v,chen2024diffusionforcing,yin2025causvid,huang2025selfforcing,liu2025rollingforcing}. Streaming editors follow editing instructions~\citep{wang2026liveedit,zhao2026sanastreaming}, transform live video from text prompts~\citep{feng2025streamdiffusionv2}, transfer garments or objects from references~\citep{joyai2026}, or keep the reference scene~\citep{li2026editalive}. Vidu S2 Editing~\citep{zhang2026vidus2} supports character replacement. Neither it nor EditStream~\citep{editstream2026} reports throughput for this task (Sec.~\ref{sec:related}).
XMax~\citep{xmax2026x2} replaces characters in live camera feeds. In some long videos we evaluated, the generated character's appearance gradually drifted from the reference.

Real-time character replacement poses two related challenges. \textbf{First, motion conditioning without pixel alignment enlarges the attention context.} Character replacement changes silhouette, hair, clothing, and physique, so the target is not pixel-aligned with the performer, and channel concatenation~\citep{editstream2026} would fuse misaligned positions. The in-context driving tokens of Bernini-R~\citep{bernini2026} avoid this but double the tokens per frame. A causal window over both streams would also cache past driving latents, although each frame's motion is given by its time-aligned driving latent. \textbf{Second, pipelined denoising limits how clean the appearance context can be.} Appearance must be carried forward from earlier frames. To keep pace with the input, step pipelining~\citep{kodaira2025streamdiffusion,feng2025streamdiffusionv2} denoises consecutive frames concurrently at different steps. A four-step generator can run its steps as two stages on two GPUs. Without stalls or extra passes, a step can then read only states its own stage has computed. Neighbor Forcing (NF)~\citep{zhen2026soulxliveact} meets this constraint, but the first step of each stage reads the preceding frames at its own noise level, so on the first GPU it reads pure noise. In the frames shown in Fig.~\ref{fig:nf_flicker}, the white stripes on the blue sleeves are less distinct under NF than under our Stage-Local Forcing (SLF). We hypothesize that cleaner context is a better reference for these textures. Cleaner context from cached clean history~\citep{yin2025causvid,huang2025selfforcing,joyai2026} or a shared near-final state~\citep{liu2026diagdistill} costs extra passes or serializes the stages.

We present \textbf{\modelname}, a 1.3B four-step autoregressive diffusion model with three components. First, \textbf{Dual-Stream Asymmetric Attention} (DSAA, Sec.~\ref{sec:dsaa}) keeps the in-context driving tokens but not their history. Each driving or target query reads the reference, a first-frame attention sink~\citep{xiao2024streamingllm,liu2025rollingforcing,yang2025longlive}, the target latents in a causal window, and only the time-aligned driving latent~\citep{joyai2026,zhang2026vidus2}, so no driving latent enters the cache. Second, \textbf{SLF} (Sec.~\ref{sec:slf}) enables the first step of each pipeline stage to attend to cached non-sink window history one denoising step cleaner than its query, while the second step reuses the same history at its own noise level. This introduces no additional forward passes or cross-GPU cache transfers. Third, \textbf{Cross-Timestep Fine-Tuning} (CTFT, Sec.~\ref{sec:ctft}) teaches the model to use this history. When flow matching~\citep{lipman2022flow,liu2022flow} noises all frames to one timestep, the model never sees history cleaner than its query. CTFT trains with such history before distribution matching distillation (DMD)~\citep{yin2024one} by packing two copies of the target, noised at the query and context timesteps of one stage, into one sequence.

Training data is another bottleneck. No real video shows a new character performing the same motion in the same scene, and using real video as the target~\citep{refvideo6m2026,bernini2026,li2026editalive} limits the target to the filmed person. Our \textbf{progressive synthetic data pipeline} (Sec.~\ref{sec:data}) drives two characters with one source video, screens the pairs with vision-language model (VLM) review, and refines a 14B offline model over three generate--filter--retrain rounds to produce targets for the streaming model.

On four RTX PRO 6000 GPUs, \modelname sustains 41 FPS at $480\times832$. On a 24 fps input stream, steady-state latency averages 397\,ms per frame (Sec.~\ref{sec:exp_efficiency}). On short- and long-video benchmarks of 100 cases each, its MLLM-Scores (out of 5, Sec.~\ref{sec:exp_setup}) of 4.397 and 4.372 are 0.097 and 0.167 above those of the runner-up XMax, and its Sync-C/D~\citep{chung2016out} on the talking-head cases are the best. In a blind comparison of four methods on 40 clips (Sec.~\ref{sec:exp_human_evaluation}), 20 raters gave \modelname{} the largest overall first-choice share (41.67\%), ahead of Vidu S2 Editing (36.46\%). Our contributions are as follows.

\begin{enumerate}
    
    \item SLF, our main technical contribution, is a context rule for pipelined few-step autoregressive diffusion that caches one noise level per stage for window history instead of NF's two and has Align Forcing~\citep{li2026editalive} and NF as special cases. CTFT adapts the model to SLF before DMD.

    \item \modelname combines SLF with DSAA for real-time reference-guided character replacement. Once the first frame lies outside the sliding window, DSAA caches 4/7 as many history tokens per layer as a two-stream window with the same sink.

    \item The progressive synthetic data pipeline supplies pairs that real footage cannot provide. We compare \modelname with streaming and offline methods and run ablations and a blind human study.
\end{enumerate}

\section{Related Work}
\label{sec:related}

\paragraph{Character animation and replacement}
Animate Anyone~\citep{hu2024animateanyone}, MIMO~\citep{men2024mimo}, and VACE~\citep{jiang2025vace} animate or edit characters from reference images.
Wan-Animate~\citep{cheng2025wananimate} unifies character animation and replacement. Its replacement mode is the offline counterpart of our task, and Wan-Animate-2~\citep{wang2026wananimate2} is one of the animators that render our training pairs.
Bernini~\citep{bernini2026} pairs a Qwen2.5-VL-7B planner~\citep{bai2025qwen25vl} with a DiT renderer from the Wan family~\citep{wan2025wan}. The renderer places source, reference, and target tokens in the same sequence.
VINO~\citep{chen2026vino} and Kiwi-Edit~\citep{lin2026kiwiedit} edit videos from omni-modal context, instructions, and reference images.
All of these methods process entire clips offline.
Real-time portrait animation~\citep{guo2024liveportrait,li2026personalive} takes the scene from the reference, and face-swapping tools~\citep{deepfacelive} replace only the face.

AnyTalker~\citep{zhong2025anytalker} drives each speaker in a shared scene with a separate audio track. Echo~\citep{xue2025echo} draws on speech, a partner's movements, and dialogue semantics to generate conversational motion.
CastDirector~\citep{zhong2026castdirector} jointly generates audio and video from a first frame and a screenplay that assigns dialogue and actions to individual characters.
In \modelname{}, the live camera supplies the performance, scene, and props, and the reference image specifies the character.

\paragraph{Autoregressive visual generation}
In class-conditional image generation, TransDiff~\citep{zhen2025marrying} conditions each new image on earlier samples of the same class.
For video, Lumos-1~\citep{Yuan2025Lumos-1} generates successive latent frames using masked discrete diffusion within each frame. InfinityStar~\citep{InfinityStar} generates successive clips and refines spatial detail from coarse to fine within each clip.

\paragraph{Autoregressive video diffusion and forcing}
StreamingT2V~\citep{henschel2024streamingt2v} generates long videos autoregressively, and Diffusion Forcing~\citep{chen2024diffusionforcing} trains with independent per-frame noise levels.
PA-VDM~\citep{xie2025progressive} assigns progressively higher noise levels to successive chunks in a sliding window.
CausVid~\citep{yin2025causvid} distills a bidirectional model into a few-step causal student with DMD~\citep{yin2024one}, and Self Forcing~\citep{huang2025selfforcing}, Self-Forcing++~\citep{cui2025self}, and Resampling Forcing~\citep{guo2025resamplingforcing} train on self-generated history.
StreamingLLM~\citep{xiao2024streamingllm}, Rolling Forcing~\citep{liu2025rollingforcing}, and LongLive~\citep{yang2025longlive} keep attention sinks in a bounded cache.

FilmWeaver~\citep{luo2026filmweaver} keeps keyframes across shots and a separate frame history within each shot. Forcing-KV~\citep{ji2026forcing} prunes cached tokens according to the role of each attention head.
Methods also differ in the noise level of the stored history. Ca2-VDM~\citep{2411.16375} reuses the keys and values of denoised chunks across later denoising steps. NF~\citep{zhen2026soulxliveact} reads past frames at the query timestep, Diagonal Distillation~\citep{liu2026diagdistill} re-noises clean outputs to a low level, and Vidu S2~\citep{zhang2026vidus2} sets noise levels separately for its backbone and refiner caches.
StreamDiffusion~\citep{kodaira2025streamdiffusion} batches and StreamDiffusionV2~\citep{feng2025streamdiffusionv2} pipelines denoising steps across inputs and GPUs.
SLF sets the history context of such a step pipeline stage by stage without the extra pass of clean-history caching~\citep{yin2025causvid,huang2025selfforcing,joyai2026}. Like Diagonal Forcing~\citep{liu2026diagdistill}, it conditions some steps on context cleaner than the query (Sec.~\ref{sec:slf} relates it to NF, Align Forcing~\citep{li2026editalive}, and Vidu S2).
CTFT noises its context copies at the timesteps SLF uses at inference, instead of keeping them clean or noising them randomly.

\paragraph{Streaming video editing and live avatars}
StreamV2V~\citep{liang2025streamv2v} and Live2Diff~\citep{xing2024live2diff} perform streaming text-driven video-to-video translation, and LiveEdit~\citep{wang2026liveedit} and SANA-Streaming~\citep{zhao2026sanastreaming} edit video streams from instructions.
StreamDiffusionV2~\citep{feng2025streamdiffusionv2} also edits live video from text prompts.
EditStream~\citep{editstream2026} distills a DiT~\citep{peebles2023scalable} that unifies tasks including reference-guided V2V into a block-causal student and injects pixel-aligned conditions by channel concatenation.
JoyAI-Video-Edit~\citep{joyai2026} edits from open-ended instructions and an optional reference. Its active chunks attend to the aligned source chunk, a first-chunk sink, a sliding history window, and a global reference. Its reference-guided examples transfer garments and objects, whereas its person replacements are specified by text.
EditaLive~\citep{li2026editalive}, built on Wan-Animate, edits a streamer's appearance from text. Its qualitative cross-character results keep the reference image's scene.
Vidu S2 Editing~\citep{zhang2026vidus2}, a closed system, edits streams from text and an optional reference, including character replacement, but reports no frame rate, latency, or hardware for its editor. Its frame-aligned attention lets each target frame read only the uncached, time-aligned source frame. Section~\ref{sec:dsaa} describes the attention mask and key--value cache used by DSAA.
Streaming avatars~\citep{huang2025liveavatarstreamingrealtime,zhen2025teller,zhen2026soulxliveact} are driven by audio rather than live video.
\modelname replaces the live performer with an arbitrary, possibly stylized or non-human, reference character, and differs from these editors mainly in the context rule of its step pipeline (SLF) and its training (CTFT).

\paragraph{Data for reference-guided video editing}
Kiwi-Edit~\citep{lin2026kiwiedit} releases RefVIE, about 476K instruction- and reference-guided video editing triplets.
RefVideo-6M~\citep{refvideo6m2026}, Bernini~\citep{bernini2026}, and Omni-R2V from OmniVBench~\citep{li2026omnivbench} keep real videos as targets and synthesize the inputs, and EditaLive~\citep{li2026editalive} uses real reconstruction targets to avoid the expression mismatches of synthetic pairs.
Real targets, however, exist only when the target character is the filmed person.
JoyAI-Video-Edit~\citep{joyai2026} synthesizes targets by keyframe propagation or latent-shared image-to-video generation.
Like the latter, our symmetric pair synthesis (Sec.~\ref{sec:data-why-symmetric}) makes both videos synthetic, but takes the shared motion from one real performance video, not from shared early latents.

\section{Data}
\label{sec:data}
\begin{figure}[!htbp]
    \centering
    \includegraphics[width=0.9\linewidth]{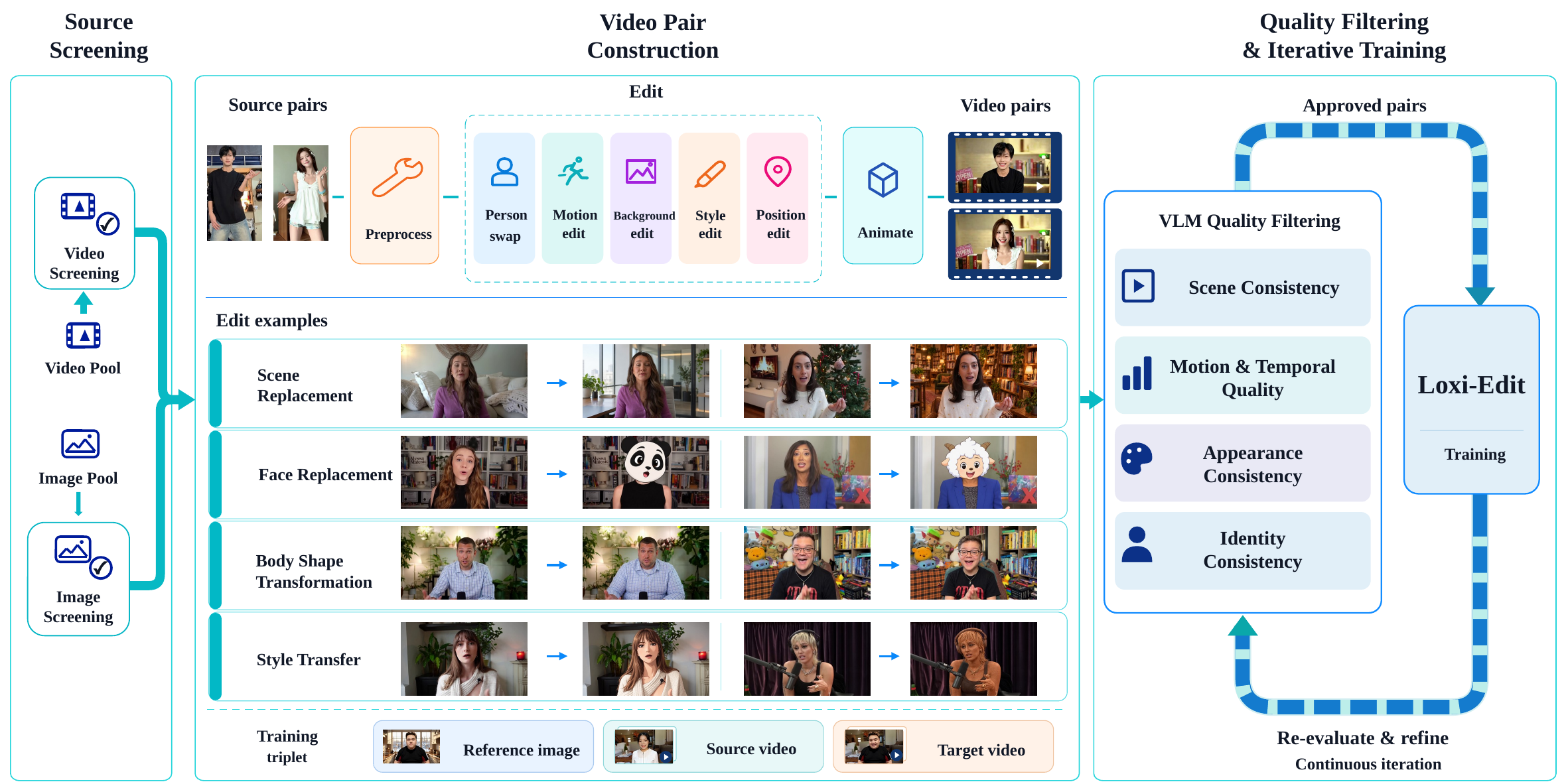}
    \caption{Progressive synthetic data pipeline (symmetric synthesis branch).
    \emph{Left:} source and reference screening.
    \emph{Middle:} we make two edits of the same frame, one per reference character ($r_A$, $r_B$). One animator takes both approved edits and the source video $s$ to produce $(V_A,V_B)$. Either clip of an accepted pair can serve as $c$ (``Source video,'' bottom).
    \emph{Right:} quality checks.
    After iterative training, \offlinemodelname{} supplies CTFT targets for the 1.3B streaming model.}
    \label{fig:data-pipeline}
\end{figure}

A source video records the original performer, but matching footage of a chosen replacement performing the same motion in the same scene is rarely available.
Our progressive synthetic data pipeline (Fig.~\ref{fig:data-pipeline}) constructs such pairs by animating two characters with one performance. We train and refine the 14B offline model \offlinemodelname{} on filtered triplets to generate CTFT targets for the 1.3B streaming \modelname{}.

\subsection{Source Screening and Pair Construction}
\label{sec:data-screening}
\label{sec:data-construction}

We screen our collection of about 1M talking-head and dance videos for visual quality and suitability for synthesis while balancing performance scenarios.
In the talking-head and dance batches we audited, we checked identity consistency within each source video using cosine similarity between ArcFace embeddings~\citep{deng2019arcface}.
We extract character references from videos or generate them with Qwen-Image~\citep{wu2025qwenimage} and Seedream~4.5~\citep{bytedance2025seedream45}. They depict photorealistic people, anime characters, stylized characters, and animals. Each must show one clearly recognizable subject suitable for segmentation and pose extraction.

\paragraph{Reference frames and pairing}
Frontal-face candidate ranking combines a sharpness score, defined by the variance of the discrete Laplacian~\citep{pechpacheco2000diatom} over the face region, with a frontalness score:
\begin{equation}
  \begin{gathered}
  S_{\mathrm{sharp}}(I)=\operatorname{Var}(\Delta I_{\mathrm{face}}),\\
  S_{\mathrm{rank}}(I)=S_{\mathrm{frontal}}(I)\bigl(1+S_{\mathrm{sharp}}(I)\bigr).
  \end{gathered}
  \label{eq:app-reference-ranking}
\end{equation}
RetinaFace~\citep{deng2020retinaface} supplies five facial landmarks. To form the shortlist, we use the ranking in Eq.~\eqref{eq:app-reference-ranking}, screen for frontal faces, and favor open eyes and suitable body orientation. Qwen3-VL-235B-A22B~\citep{bai2025qwen3vl} makes the final selection from typically five candidates.

DWPose~\citep{yang2023dwpose} keypoints guide SAM2 tiny~\citep{ravi2025sam2} to segment the character, mask, and pose-guided scene image. Within a domain (talking-head or dance), we shuffle character references into a cycle and assign two distinct adjacent characters to each scene. Cross-domain pairing balances usage counts to differ by at most one and excludes repeated characters within a pair. Edited style, head, or body-shape variants can derive from the same reference. Reference selection is therefore not independent and identically distributed sampling. Style, head, and body-shape edits alter reference appearance. Reference-background (scene replacement) edits alter only the context of the reference, while the paired videos still share the source scene and the source video still drives timing.

\paragraph{Symmetric pair construction}
In the main image-editing branch, Qwen-Image-Edit~\citep{qwen2025imageedit} places each character into the scene. Qwen3-VL-Plus~\citep{bai2025qwen3vl} checks anatomy, compares each edit with its own reference for identity and clothing, and checks that the two edits preserve the same scene.
For symmetric pairs, one animator (Wan-Animate-2~\citep{wang2026wananimate2}, Bernini~\citep{bernini2026}, or PerformRecast~\citep{liang2026performrecast}) animates both edited images with the same source video $s$ to produce $(V_A,V_B)$.
The image-editing instructions are given in Appendix~\ref{sec:app-edit-prompts}.

Each qualified symmetric pair is used in both directions:
\begin{equation}
    \mathcal{T}=\{(r_B,V_A,V_B),\ (r_A,V_B,V_A)\},
    \qquad (r,c,y)\in\mathcal{T},
    \label{eq:training-triplet}
\end{equation}
where $r$ is the original target-character reference, $c$ the conditioning video, and $y$ the target video.
Their VAE encodings give the reference, driving, and target latents of Sec.~\ref{sec:method}.

\paragraph{Why symmetric synthetic pairs}\label{sec:data-why-symmetric}
Retaining real footage as the target limits target characters to people already filmed~\citep{refvideo6m2026,bernini2026,li2026editalive}, so arbitrary stylized, non-human, or differently proportioned characters often lack real targets, and reverse construction with masks can couple input and target silhouettes~\citep{refvideo6m2026}.
The symmetric branch renders both videos with the same scene, driver, and animator to reduce rendering differences unrelated to the character change.
Either synthetic character can become the target, so both sides require review.

\subsection{Training Data Composition}
\label{sec:data-families}

The round-0 training set $\mathcal{D}_0$ contains two families according to whether the target is filmed or synthesized.
The first family comprises \emph{real-target triplets}, in which the reconstruction target $y$ is a filmed video and the condition $c$ is an animator output driven by the performer's motion. These triplets are used in one direction only, with the filmed video as the target.
The second comprises \emph{synthetic-target pairs}, in which the target itself is animator-rendered and a subset is additionally used with input and target exchanged.
Table~\ref{tab:pair_export_snapshot} reports both families together.

\paragraph{Real-target triplets}
$\mathcal{D}_0$ contains 26,881 real-target triplets, with 13,269 from talking-head videos and 13,612 from dance videos.
In each triplet, $r$ is an image of the filmed performer with a replaced background, $c$ is an animator output that renders another character with the performer's motion, and $y$ is the real video.
As in EditaLive~\citep{li2026editalive}, we retain real video as the reconstruction target to avoid expression errors introduced by target synthesis.

\paragraph{Synthetic-target pairs}
Table~\ref{tab:pair_export_snapshot} groups these pairs by source scene (talking-head or dance) and target appearance.
In the real--synthetic branches for cartoon-head and full-body cartoon targets, the conditioning video $c$ is the filmed performance and the target video $y$ is its animated counterpart.
For real-person and body-shape-edited targets in this family, the animator renders both $c$ and $y$.
RefVideo-6M mitigates silhouette coupling by replacing half of its masks with
bounding rectangles~\citep{refvideo6m2026}, and our input--target swapping
follows prior pair reversal~\citep{bernini2026,refvideo6m2026}.
Synthetic conditions can still differ from real test videos (Sec.~\ref{sec:limitations}). This motivates including the real-target family, which provides supervision from filmed performances.

\paragraph{Usage directions}
We use real-target records, cartoon-head pairs, and full-body cartoon pairs in one direction.
For the 12,328 real-person pairs and 586 body-shape-edited pairs, we also swap the videos and use the new target character's reference image (Eq.~\eqref{eq:training-triplet}).
Adding these 12,914 reverse triplets to the 48,262 records gives 61,176 training triplets in $\mathcal{D}_0$. We report this total as about 60K triplets in Sec.~\ref{sec:exp_ablation}.

\paragraph{Distribution across scenes and appearances}
Of the 48,262 records, 26,881 (55.70\%) have filmed targets and 21,381 (44.30\%) have synthetic targets.
Dance scenes account for 24,149 records (50.04\%) and talking-head scenes for 24,113 (49.96\%).

\begin{table}[!htbp]
  \centering
  \caption{Round-0 records by target origin, source scene, and target appearance. Each real-target triplet and each synthetic pair is counted once before expansion. Shares are rounded percentages of all 48,262 records.}
  \label{tab:pair_export_snapshot}
  \footnotesize
  \setlength{\tabcolsep}{3pt}
  \begin{tabular*}{\linewidth}{@{\extracolsep{\fill}}lrrrr@{}}
    \toprule
    Target appearance & Dance & \shortstack{Talking-\\head} & Total & Share (\%) \\
    \midrule
    \multicolumn{5}{l}{\emph{Real target}} \\
    Real person               & 13,612 & 13,269 & 26,881 & 55.70 \\
    \midrule
    \multicolumn{5}{l}{\emph{Synthetic target}} \\
    Real person               &  6,261 &  6,067 & 12,328 & 25.54 \\
    Body-shape-edited         &     -- &    586 &    586 &  1.21 \\
    Cartoon head              &     -- &    720 &    720 &  1.49 \\
    Full-body cartoon         &  4,276 &  3,471 &  7,747 & 16.05 \\
    \emph{Synthetic subtotal} & 10,537 & 10,844 & 21,381 & 44.30 \\
    \midrule
    Total                     & 24,149 & 24,113 & 48,262 & 100.00 \\
    \bottomrule
  \end{tabular*}
\end{table}

\subsection{Quality Filtering}
\label{sec:data-filtering}

For video pairs, we check whether backgrounds, occlusions, and handheld objects agree across the two clips (Fig.~\ref{fig:data-pipeline}, right).
We check identity and clothing by comparing the first frame of each clip with its character reference. Appendix~\ref{sec:app-review-prompts} gives the review prompts.

\paragraph{Image admission}
The main image batch is reviewed by Qwen3-VL-Plus under the \texttt{abcd-v3} protocol, using API model \texttt{qwen3-vl-plus}. Here, $A=r_A$ and $D=r_B$ are the two original character references used as $r$ in Eq.~\eqref{eq:training-triplet}, and $B,C$ their respective edited images, which are the animator inputs. Identity and appearance are compared within $A$--$B$ and $D$--$C$. Scene, subtitle, and handheld-object consistency are compared between $B$ and $C$. Structured \texttt{pass/fail/unknown} judgments also check integration, hair, clothing and its text/patterns, accessories, physique, and anatomy.

A local background check uses person-box-guided GrabCut~\citep{rother2004grabcut} and excludes the union of both person masks and their dilated boundaries. In the remaining common background, a pixel is changed if any normalized RGB channel differs by more than $18/255$. The changed fraction must be at most 8\%, and the comparable background must contain at least $\max\{1{,}024,0.1WH\}$ pixels for an image of size $W\times H$.

Up to three paired crop candidates may be proposed, subject to complete head/face visibility, safety margins, and equal output dimensions, before full VLM rechecking. Clothing differences can be repaired only when a valid crop removes the differing region and passes rechecking. Cropping cannot exempt identity, hair, accessory, physique, or anatomy errors. Of 32,352 candidate image pairs in this batch, 926 pass directly and 7,155 after cropping, totaling 8,081 (24.98\%). The remaining 16,052 are rejected, 8,177 require review, and 42 have errors. Review and error records are not admitted.

\paragraph{Video admission}
Paired-video review uploads two separate MP4 files and aggregates per-item \texttt{yes/no/unsure} responses with Boolean rules. The client does not fix a sampled-frame count, and server-side decoding and sampling details are not recorded. Checks cover background, first-frame composition, person--furniture occlusion, handheld-object presence and appearance, translucent hands/prop remnants, anatomy, regular black-block artifacts, and mismatched lighting flicker. Most critical fields reject \texttt{unsure}, but the handheld-mismatch rule triggers only on explicit presence conflicts or appearance mismatches.

\paragraph{Reference-to-first-frame review}
Identity review receives four images: $r_A$, the $t=0$ frame of $V_A$, $r_B$, and the $t=0$ frame of $V_B$. It compares each reference only with its corresponding output. Identity, face, apparent gender, hairstyle, and clothing must receive affirmative judgments, with no explicit black-block artifact. Uncertain identity or appearance judgments do not pass.

\subsection{Iterative Training}
\label{sec:data-self-training}

We initialize $\theta_0$ with Bernini-R-14B~\citep{bernini2026} and fine-tune it by flow matching~\citep{lipman2022flow,liu2022flow} on the round-0 triplets $\mathcal{D}_0$, giving \offlinemodelname{} $\theta_1$, a bidirectional (offline) RV2V model (Table~\ref{tab:training_stages}).
In each round $t\ge1$, $\theta_t$ generates a candidate target video $y$ for each $(r,c)$. Candidates that pass the applicable checks against $c$ and $r$ form $\mathcal{D}_t$. We then update $\theta_t$ on $\mathcal{D}_0\cup\dots\cup\mathcal{D}_t$ to obtain $\theta_{t+1}$.
In round $T=3$, $\theta_3$ supplies candidates for $\mathcal{D}_3$. The resulting model $\theta_4$ generates the target video $y$ for each input pair $(r,c)$ used to train the 1.3B \modelname{} with CTFT.
Table~\ref{tab:ablation_data} compares training the 1.3B model on $\mathcal{D}_0$ and on these targets.
\section{Method}
\label{sec:method}

\begin{figure}[!htbp]
  \centering
  \includegraphics[width=1.0\linewidth]{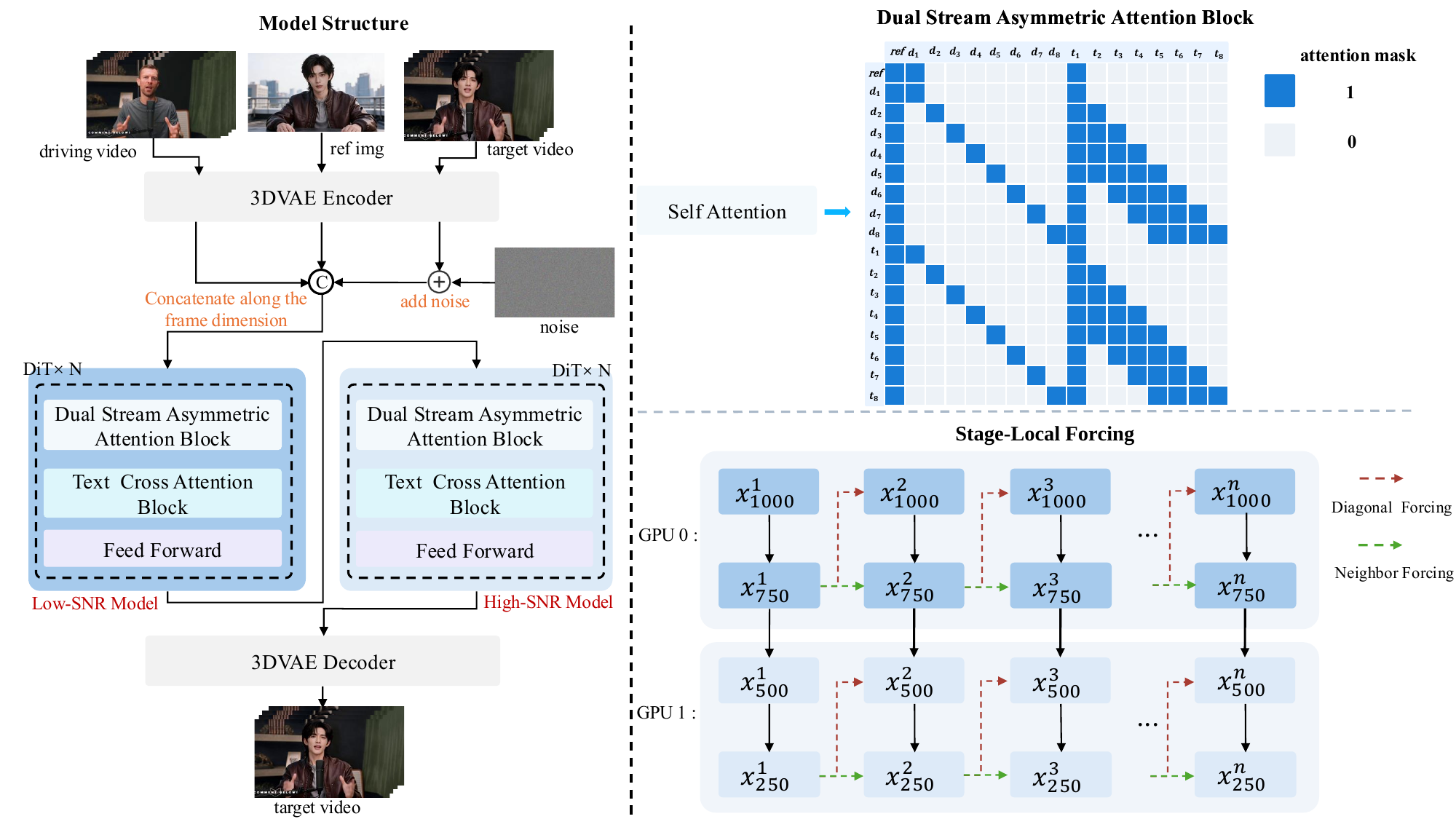}

  \caption{Overview of \modelname. \textbf{Left:} the two-expert streaming DiT from Bernini-R-1.3B~\citep{bernini2026} (``Low-SNR Model'': high-noise expert; ``High-SNR Model'': low-noise expert; ``DiT$\times$N'': stacked blocks). \textbf{Top right:} the DSAA mask (rows: queries; ``ref'', $d_i$, $t_i$ denote $r$, $d^{i}$, $x^{i}$). \textbf{Bottom right:} SLF context edges on the two GPUs (Eq.~\eqref{eq:slf}); green/red dashed: same-step/one-step-cleaner context. Frames in this panel are numbered locally, excluding the sink.}
  \label{fig:pipe}
\end{figure}

DSAA (Sec.~\ref{sec:dsaa}) determines which tokens each query sees, SLF (Sec.~\ref{sec:slf}) selects the noise level at which window history is read, and CTFT (Sec.~\ref{sec:ctft}) trains the model to use that history before distillation.
\subsection{Overview and Streaming Formulation}
\label{sec:method-overview}

\paragraph{Inherited architecture}
We initialize the streaming \modelname from Bernini-R-1.3B, the renderer-only model of Bernini~\citep{bernini2026}. A high-noise Diffusion Transformer (DiT)~\citep{peebles2023scalable} expert handles the early denoising steps and a low-noise expert the late ones. We retain the video VAE, the text encoder, and in-context sequence conditioning (Fig.~\ref{fig:pipe}, left). A fixed replacement instruction (Appendix~\ref{sec:streaming-prompts}) enters through cross-attention as $c_{\text{text}}$. The first VAE latent frame represents one RGB frame and each subsequent latent frame represents four. Below, ``frame'' means a latent frame $i\in\{1,\dots,F\}$.

\paragraph{Tokens and noise levels}
The reference, driving, and target latents $r$, $d^{1:F}$, and $x^{1:F}$ are concatenated along the token sequence, as in Bernini-R\@. Each latent frame contributes $N$ tokens per stream, and the reference $N_r$. We write $x^{i}_{\tau}$ for the target latent of frame $i$ at timestep $\tau\in[0,1000]$, with $x^{i}_{\tau}=(1-\sigma_\tau)x^{i}_{0}+\sigma_\tau\epsilon$, $\epsilon\sim\mathcal{N}(0,\mathbf{I})$, in training ($\sigma_{1000}=1$, $\sigma_0=0$), where $G_\theta$ predicts the velocity $v^{i}_{\tau}=\epsilon-x^{i}_{0}$. At inference, $x^{i}_{\tau}$ is the sampler state. The timestep also selects the expert.

\paragraph{Frame-wise autoregressive generation}
\modelname generates the target stream frame by frame with a four-step sampler at timesteps $(\tau_1,\dots,\tau_4)=(1000,750,500,250)$, with $\tau_5=0$.
Let $\mathcal{H}^{i}_{\kappa}$ denote the set of past target latents used to generate frame $i$. The set is empty for the first frame. For $i>1$, it contains the first-frame sink $x^{1}$ and the latent $x^{j}_{\kappa}$ of each other past frame $j$ in the causal window $\mathcal{W}_i=\{\max(1,i-w+1),\dots,i\}$ ($w=4$).
At step $k\in\{1,\dots,4\}$,
\begin{equation}
\label{eq:ar}
\begin{aligned}
x^{i}_{\tau_{k+1}} &= \Phi\Big(x^{i}_{\tau_k},\ G_\theta\big(x^{i}_{\tau_k},\tau_k;\ r,\,d^{i},\,\mathcal{H}^{i}_{\kappa(\tau_k)},\,c_{\text{text}}\big)\Big),\\
x^{i}_{\tau_1} &= x^{i}_{1000}\sim\mathcal{N}(0,\mathbf{I}),\\
\mathcal{H}^{i}_{\kappa} &= \{x^{1}\}\cup\{x^{j}_{\kappa}:\ j\in\mathcal{W}_i,\ 1<j<i\}\ (i>1),\ \mathcal{H}^{1}_{\kappa}=\varnothing,
\end{aligned}
\end{equation}
where $\Phi$ is one sampler update and the output is $\hat{x}^{i}=x^{i}_{0}$. The model reads the target history through cached keys and values. SLF selects the timestep $\kappa(\tau_k)$ for the non-sink window frames (Sec.~\ref{sec:slf}). Frame $i$ also attends to the reference $r$ and takes only the time-aligned latent $d^{i}$ from the driving stream.

\subsection{Dual-Stream Asymmetric Attention}
\label{sec:dsaa}

\paragraph{Definition}
DSAA keeps the in-context driving tokens of Bernini-R~\citep{bernini2026}, so each target token can attend to any position of the time-aligned driving frame. For both driving and target queries at frame $i$, the only driving input is $d^{i}$. Both also attend to the reference $r$, the first target latent $x^{1}$ as an attention sink~\citep{xiao2024streamingllm}, and the target latents in $\mathcal{W}_i$. The reference reads itself and the first frame. Figure~\ref{fig:pipe} (top right) shows the set $\mathcal{A}(z)$ of tokens visible to each query $z$:
\begin{equation}
\label{eq:dsaa}
\begin{aligned}
\mathcal{A}(r) &= \{r,\,d^{1},\,x^{1}\},\\
\mathcal{A}(d^{i}) = \mathcal{A}(x^{i}) &= \{r,\,d^{i},\,x^{1}\}\cup\{x^{j}:\ j\in\mathcal{W}_i\}.
\end{aligned}
\end{equation}

\paragraph{Context Construction and KV-Cache}
DSAA caches the keys and values of the first-frame target sink and the preceding target latents in a sliding window. SLF selects the noise level at which window history is read. Driving latents serve only their time-aligned frames and are never cached.

\paragraph{Attention cost}
VSA~\citep{VSA} learns which spatiotemporal tiles receive token-level attention. In DSAA, the stream and frame index determine the visible keys by Eq.~\eqref{eq:dsaa}, so we can count them directly.
Let $N_r$ and $N$ be the token counts for the reference and one latent frame, respectively. At each denoising step, latent frame $i$ contributes $2N$ driving and target queries. For $i>w$, each of these queries reads $N_r+(w+2)N=N_r+6N$ keys. For $i\le w$, the sink lies in the window, and each frame query reads $N_r+(i+1)N$ keys. For $i>w$, a $w$-frame window over both streams with the same target sink reads $N_r+(2w+1)N=N_r+9N$ keys. DSAA thus needs roughly one third fewer attention FLOPs, a ratio of $(N_r+6N)/(N_r+9N)$. Once the sink lies outside the window ($i>w$), the sink and $w-1$ past target frames contribute $4N$ history tokens per layer, excluding the reference. The two-stream window also caches $w-1$ past driving frames, for a total of $7N$ history tokens. Only the window part is exactly halved ($3N$ vs.\ $6N$). Projections, text cross-attention, and feed-forward layers still process all $2N$ tokens, so the end-to-end savings are smaller. The length-independent bound on per-frame cost comes from the sliding window and the sink, not from the asymmetry. The two-stream baseline shares this bound.

\paragraph{Positional encoding and the reference}
We keep the segment-aware 3D RoPE (SA-3D RoPE) of Bernini~\citep{bernini2026}. Standard 3D RoPE~\citep{su2024roformerRoPE} encodes only the position of a token within its own segment, so reference, driving, and target tokens at the same time, height, and width coordinates $(t,h,u)$ receive identical rotations and cannot be told apart by position. SA-3D RoPE assigns each segment an index $s$: all target latents $x^{i}$, including the sink $x^{1}$ and the window latents, take $s=0$, the driving latents $d^{i}$ take $s=1$, and the reference $r$ takes $s=2$. It multiplies the standard 3D RoPE rotation $\rho_{t,h,u}$ of each token by a segment rotation $\rho^{\text{seg}}_{s}$, a 1D RoPE of position $s$ over all channels, giving $\tilde{\rho}_{t,h,u,s}=\rho_{t,h,u}\odot \rho^{\text{seg}}_{s}$. Since $\rho^{\text{seg}}_{0}$ is the identity, target tokens keep the standard 3D RoPE. In attention, the segment part reduces to the difference between the segment indices of the query and the key. Tokens within a segment thus keep their spatiotemporal relations, while tokens from different segments receive a fixed offset that separates them. During streaming, temporal indices are reassigned within the attention span of each frame instead of growing with $i$. The sink $x^{1}$ always takes temporal index 0. The remaining window latents $x^{j}$ ($j\in\mathcal{W}_i\setminus\{1\}$) are numbered consecutively from 1 in temporal order, so no index exceeds $w$. The driving latent $d^{i}$ shares the index of the current frame, and the reference $r$ takes index 0. The cache stores keys before rotation and applies RoPE when they are read, so a cached latent can take a new index as the window slides. Because the reference reads $d^{1}$ and $x^{1}$, its features depend on the first frame.

\subsection{Stage-Local Forcing}
\label{sec:slf}

\paragraph{Pipeline stages}
The high-noise expert on GPU~0 runs $\mathcal{S}_1=\{1000,750\}$, and the low-noise expert on GPU~1 runs $\mathcal{S}_2=\{500,250\}$ (Fig.~\ref{fig:pipe}, bottom right). The stages process different frames concurrently (Fig.~\ref{fig:pipeline_timeline}). A pass computes keys and values for its input. The cleanest window state already cached by a stage is therefore the input to its second step. We denote its timestep by $\kappa(\tau)$: $\kappa(1000)=\kappa(750)=750$ and $\kappa(500)=\kappa(250)=250$.

\paragraph{Definition}
Both steps of a stage read the same window history. The following gives the context from Eq.~\eqref{eq:ar} for $i>1$ and the edges from the preceding frame when it is not the sink ($i>2$):
\begin{equation}
\label{eq:slf}
\begin{gathered}
\mathcal{H}^{i}_{\kappa(\tau)}=\{x^{1}\}\cup\{x^{j}_{\kappa(\tau)}:\ j\in\mathcal{W}_i,\ 1<j<i\},\\
x^{i-1}_{750}\to x^{i}_{1000},\qquad x^{i-1}_{750}\to x^{i}_{750},\\
x^{i-1}_{250}\to x^{i}_{500},\qquad x^{i-1}_{250}\to x^{i}_{250}.
\end{gathered}
\end{equation}

The arrows show which cached state of frame $i-1$ each step reads. For every other non-sink frame in the window, each step reads the state at the same timestep shown for $i-1$. NF~\citep{zhen2026soulxliveact} reads window history at the query timestep. SLF differs only at the first step of each stage ($\tau\in\{1000,500\}$), which reads history one step cleaner than the query, a Diagonal Forcing (DF) dependency~\citep{liu2026diagdistill}. At the second step ($\tau\in\{750,250\}$), history and query have the same noise level, as in NF.

\paragraph{Properties}
The stages exchange latents, not keys and values. Reusing locally cached window history needs no extra pass, unlike caching clean history~\citep{yin2025causvid,huang2025selfforcing,joyai2026}. Each stage caches window history at one noise level under SLF and at two under NF.

\begin{figure}[!htbp]
  \centering

  \includegraphics[width=.74\linewidth]{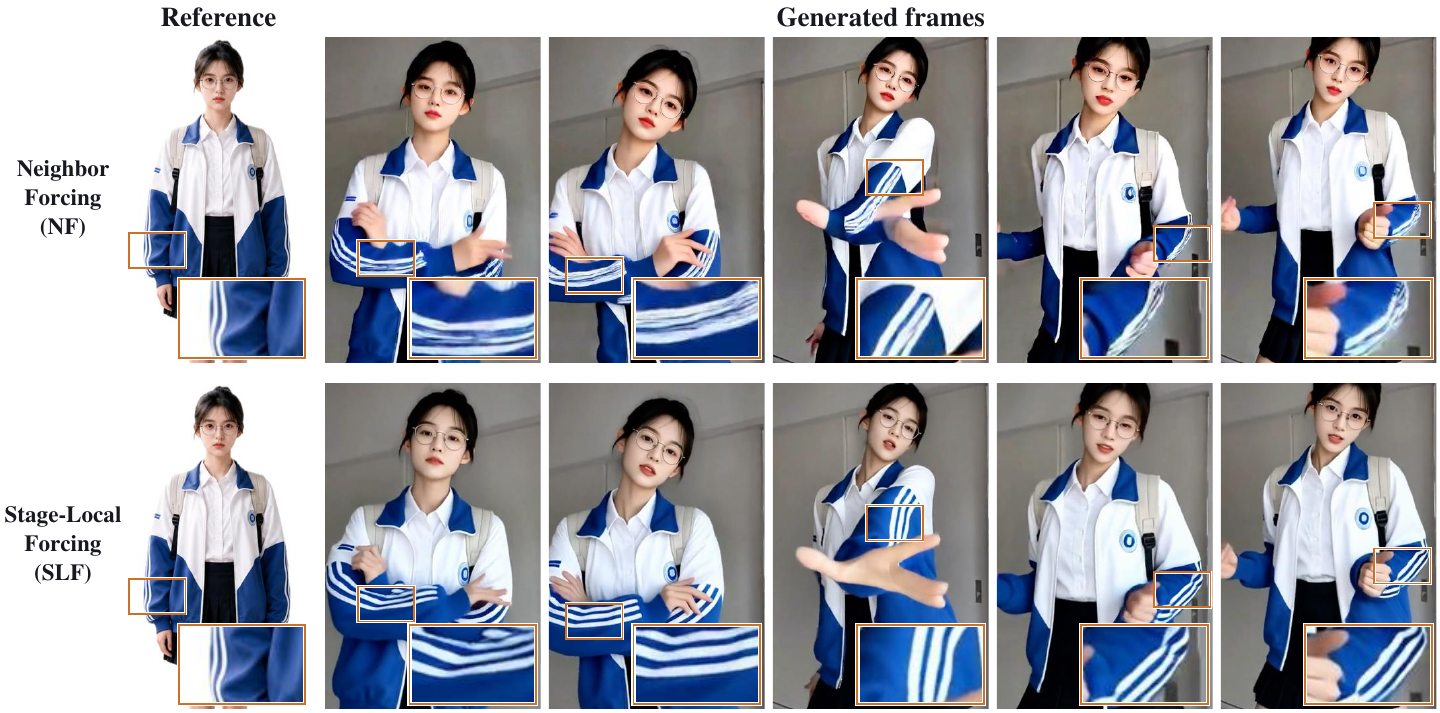}
  \caption{Sleeve texture under NF (top) and SLF (bottom) for the same input video and reference (left column). The bottom-right inset in each panel magnifies the boxed region by $2.25\times$.}
  \label{fig:nf_flicker}
\end{figure}

\paragraph{Motivation}
Under NF, the first step of $\mathcal{S}_1$ attends to pure noise of the preceding frame ($\tau=1000$) and that of $\mathcal{S}_2$ to $\tau=500$. We hypothesize that history denoised one step further provides a better reference for fine details such as the sleeve stripes in Fig.~\ref{fig:nf_flicker}.

\paragraph{Why not cleaner context everywhere}
A one-step-cleaner context at every step needs the edges $x^{i-1}_{500}\to x^{i}_{750}$ and $x^{i-1}_{0}\to x^{i}_{250}$. In regular passes, the keys and values of $x^{i-1}_{500}$ are computed only on GPU~1 by the low-noise expert, so the layers of the high-noise expert cannot use them. No regular pass takes $x^{i-1}_{0}$ as input. Each extra edge therefore costs one extra forward pass per frame. The two extra passes run the high-noise expert on $x^{i-1}_{500}$, a latent that GPU~0 itself outputs, and the low-noise expert on the clean output $x^{i-1}_{0}$. Clean-history caching costs extra passes as well, one per expert on the clean output $x^{i-1}_{0}$ (two per frame). It also makes $\mathcal{S}_1$ of frame $i$ wait for the final output of frame $i-1$, which serializes the stages. The shared near-final cache of Diagonal Distillation~\citep{liu2026diagdistill} serializes them as well.

\paragraph{Relation to prior forcing schemes}
Pipelining denoising steps follows the batched denoising of StreamDiffusion~\citep{kodaira2025streamdiffusion} and the pipeline orchestration across denoising steps in StreamDiffusionV2~\citep{feng2025streamdiffusionv2}. SLF specifies which history context each stage of such a step pipeline can read without cross-stage cache traffic. NF~\citep{zhen2026soulxliveact} is compatible with such a pipeline, but this is our observation rather than a claim of that work. EditaLive's Align Forcing~\citep{li2026editalive} is the single-stage special case of our rule. It reuses the final-step key--value states of the previous chunk for both steps of a single-GPU two-step sampler. In general, for a single network, a single stage gives $\kappa(\tau)=250$ for every $\tau$, as in Align Forcing, and one step per stage gives $\kappa(\tau)=\tau$, as in NF. Vidu S2's hybrid forcing~\citep{zhang2026vidus2} mixes teacher forcing and diffusion forcing in causal training. Its stage-specific noise levels for the history caches of its backbone and refiner are related in spirit to the stage-local context of SLF.

\subsection{Cross-Timestep Fine-Tuning}
\label{sec:ctft}

\paragraph{Motivation}
With one timestep per clip, targets see only same-step history. CTFT also trains on one-step-cleaner history before DMD~\citep{yin2024one,yin2024improved}, aiming for faster convergence and more stable training than with DMD alone.

\begin{figure}[!htbp]
  \centering
  \includegraphics[width=\linewidth]{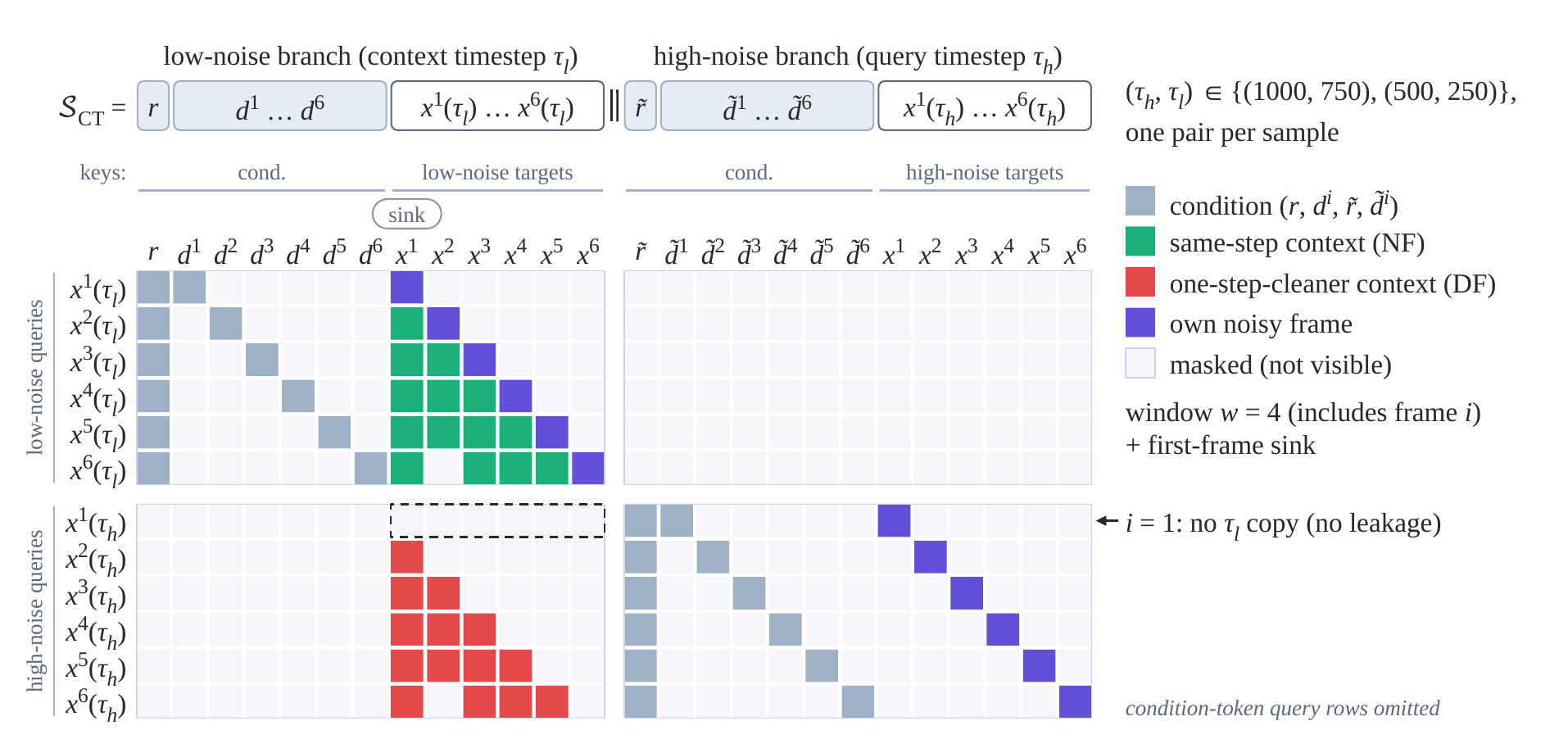}

  \caption{Cross-Timestep Fine-Tuning. Top: the packed sequence $\mathcal{S}_{\mathrm{CT}}$ (Eq.~\eqref{eq:ctft-seq}). Bottom: visibility of target queries (rows) over keys (columns) under Eq.~\eqref{eq:ctft-mask} for $F=6$ and $w=4$. Each copy reads its own first-frame sink. Colored cells are visible, and $x^{i}(\tau)$ denotes $x^{i}_{\tau}$.}
  \label{fig:ctft_mask}
\end{figure}

\paragraph{Packed sequence}
For each expert, CTFT packs two noisy copies of the same target into one training sequence (Fig.~\ref{fig:ctft_mask}, top). One copy is at the context timestep $\tau_l$ and the other at the query timestep $\tau_h$ of the same SLF stage, with $(\tau_h,\tau_l)\in\{(1000,750),(500,250)\}$, so $\tau_l=\kappa(\tau_h)$. We draw one pair per sample and form
\begin{equation}
\label{eq:ctft-seq}
\mathcal{S}_{\mathrm{CT}}=\big[\,r,\ d^{1:F},\ x^{1:F}_{\tau_l},\ \tilde{r},\ \tilde{d}^{1:F},\ x^{1:F}_{\tau_h}\,\big],
\end{equation}
where $\tilde{r}$ and $\tilde{d}^{1:F}$ condition the noisier copy at timestep $\tau_h$. Both copies use the same reference and driving inputs. We duplicate their tokens because attending to differently noised targets gives them different features.

\paragraph{Cross-timestep mask}
A cross-timestep mask defines the visibility of the target tokens (Fig.~\ref{fig:ctft_mask}, bottom). The visible sets are
\begin{equation}
\label{eq:ctft-mask}
\begin{aligned}
\mathcal{A}(x^{i}_{\tau_l}) &= \{r,\,d^{i},\,x^{1}_{\tau_l}\}\cup\{x^{j}_{\tau_l}:\ j\in\mathcal{W}_i\},\\
\mathcal{A}(x^{i}_{\tau_h}) &= \{\tilde{r},\,\tilde{d}^{i},\,x^{1}_{\tau_h},\,x^{i}_{\tau_h}\}\\
&\quad{}\cup\{x^{j}_{\tau_l}:\ j\in\mathcal{W}_i,\ 1<j<i\}.
\end{aligned}
\end{equation}
The cleaner copy at $\tau_l$ follows the same-step DSAA mask, as in the second step of a stage. The noisier copy reads its own sink and current frame, and reads the remaining window history from the $\tau_l$ copy, as in the first step (Eq.~\eqref{eq:slf}).

\paragraph{Objective}
The VAE encodes the target video $y$ generated by the final \offlinemodelname{} (Sec.~\ref{sec:data-self-training}) into clean latents $x^{1:F}_0$. We apply the flow-matching loss to both noisy copies,
\begin{equation}
\label{eq:ctft-loss}
\begin{aligned}
\mathcal{L}_{\mathrm{CT}}=\mathbb{E}_{(\tau_h,\tau_l),\,(r,c,y),\,\epsilon}\Bigl[&\tfrac{1}{2}\sum_{\tau\in\{\tau_l,\tau_h\}}\big\|G_\theta\big(x^{1:F}_{\tau},\tau;\mathcal{A},c_{\text{text}}\big)\\
&-v^{1:F}_{\tau}\big\|_2^2\Bigr],
\end{aligned}
\end{equation}
where $G_\theta$ predicts the target velocity $v^{1:F}_{\tau}$ under the mask in Eq.~\eqref{eq:ctft-mask}. In one pass over $\mathcal{S}_{\mathrm{CT}}$, the same expert learns the NF dependency from the cleaner copy at $\tau_l$ and the DF dependency from the noisier copy at $\tau_h$.

\paragraph{Relation to other pre-distillation training}
Clean-context teacher forcing pairs a noisy chunk with clean context. In the causal stages of EditaLive~\citep{li2026editalive} and JoyAI-Video-Edit~\citep{joyai2026}, the context is clean history, which JoyAI-Video-Edit later regenerates by single-step rollouts. EditStream's bidirectional teacher adaptation~\citep{editstream2026} uses clean prefix and suffix blocks. Diffusion-Forcing-style training~\citep{chen2024diffusionforcing}, as in Vidu S2~\citep{zhang2026vidus2}, samples history noise levels at random. CTFT pairs a noisier query with cleaner history to train the cross-timestep dependency used by SLF. These contexts are noised latents of the offline teacher's target videos. Training on the model's own rollouts is left to DMD. The two SLF rows in Table~\ref{tab:ablation_ctft} compare training with and without CTFT at the same total step count. Section~\ref{sec:training-config} defines a training step.

\subsection{Training and Inference Pipeline}
\label{sec:training}

\subsubsection{Training configuration}
\label{sec:training-config}

Table~\ref{tab:training_stages} summarizes the training sequence, and Table~\ref{tab:training_configuration} lists its hyperparameters.
We train the 14B offline model for 2000 steps on the filtered triplets in $\mathcal{D}_0$, including the real-target triplets in Sec.~\ref{sec:data-families}.
We then refine it over three rounds, training for 1000 steps on $\mathcal{D}_0\cup\dots\cup\mathcal{D}_t$ in round $t$.
Both stages use bidirectional attention and a flow-matching objective (Sec.~\ref{sec:data-self-training}).

At stage~3, we initialize the 1.3B streaming model from Bernini-R-1.3B and train it for 4000 CTFT steps on triplets with targets from \offlinemodelname{},
using causal DSAA, the cross-timestep mask in Eq.~\eqref{eq:ctft-mask}, and the loss in Eq.~\eqref{eq:ctft-loss}.
Stage~4 uses training reference--condition pairs for 2000 DMD~\citep{yin2024one} steps,
with causal DSAA and SLF contexts in generator rollouts.
As in DMD2~\citep{yin2024improved}, the fake-score critic is updated five times per generator update (5:1).
In stages~3 and~4, a step is one trainer iteration.
Each CTFT iteration is one optimizer update.
Each DMD iteration updates the critic, and every fifth DMD iteration also updates the generator.
The 2000 DMD steps therefore contain 400 generator updates, and the 6000-step DMD-only schedule in Table~\ref{tab:ablation_ctft} contains 1200.

\begin{table}[!htbp]
\centering

\caption{Training stages of \modelname. Stages~0--2 cover the 14B offline model and stages~3--4 the 1.3B streaming model. Table~\ref{tab:training_configuration} lists the training hyperparameters.}
\label{tab:training_stages}
\small
\setlength{\tabcolsep}{5pt}
\begin{tabularx}{\linewidth}{@{}l>{\raggedright\arraybackslash}p{3.3cm}>{\raggedright\arraybackslash}Xl@{}}
\toprule
Stage & Initialization & Training objective & Steps \\
\midrule
(0) Data-model initialization & Bernini-R-14B~\citep{bernini2026} & Released checkpoint & --- \\
(1) \offlinemodelname & Stage~(0) & Flow matching & 2000 \\
(2) Iterative refinement ($T=3$ rounds) & Previous-round model & Flow matching & 1000 per round \\
\midrule
(3) CTFT (1.3B) & Bernini-R-1.3B & Cross-timestep flow matching & 4000 \\
(4) DMD with SLF (1.3B) & Stage~(3) & Distribution matching distillation & 2000 \\
\bottomrule
\end{tabularx}
\end{table}

\begin{table}[!htbp]
\centering

\caption{Training hyperparameters for stages~1--4 of Table~\ref{tab:training_stages}. Stage~2 uses the same settings in all three rounds. In stage~4 (DMD), the generator and critic both use a learning rate of $5\times10^{-6}$.}
\label{tab:training_configuration}
\small
\setlength{\tabcolsep}{6pt}
\begin{tabularx}{\linewidth}{@{}>{\raggedright\arraybackslash}Xccc@{}}
\toprule
Stage & Learning rate & Effective batch size & Training resolution \\
\midrule
(1) \offlinemodelname & $5\times10^{-6}$ & 64 & $480\times832$ or $832\times480$ \\
(2) Iterative refinement & $5\times10^{-6}$ & 64 & $480\times832$ or $832\times480$ \\
(3) CTFT (1.3B) & $1\times10^{-5}$ & 64 & $480\times832$ or $832\times480$ \\
(4) DMD with SLF (1.3B) & $5\times10^{-6}$ & 64 & $480\times832$ or $832\times480$ \\
\bottomrule
\end{tabularx}
\end{table}

\FloatBarrier
\subsubsection{Streaming inference}
\label{sec:streaming-inference}

\begin{figure}[!htbp]
  \centering

  \includegraphics[width=\linewidth]{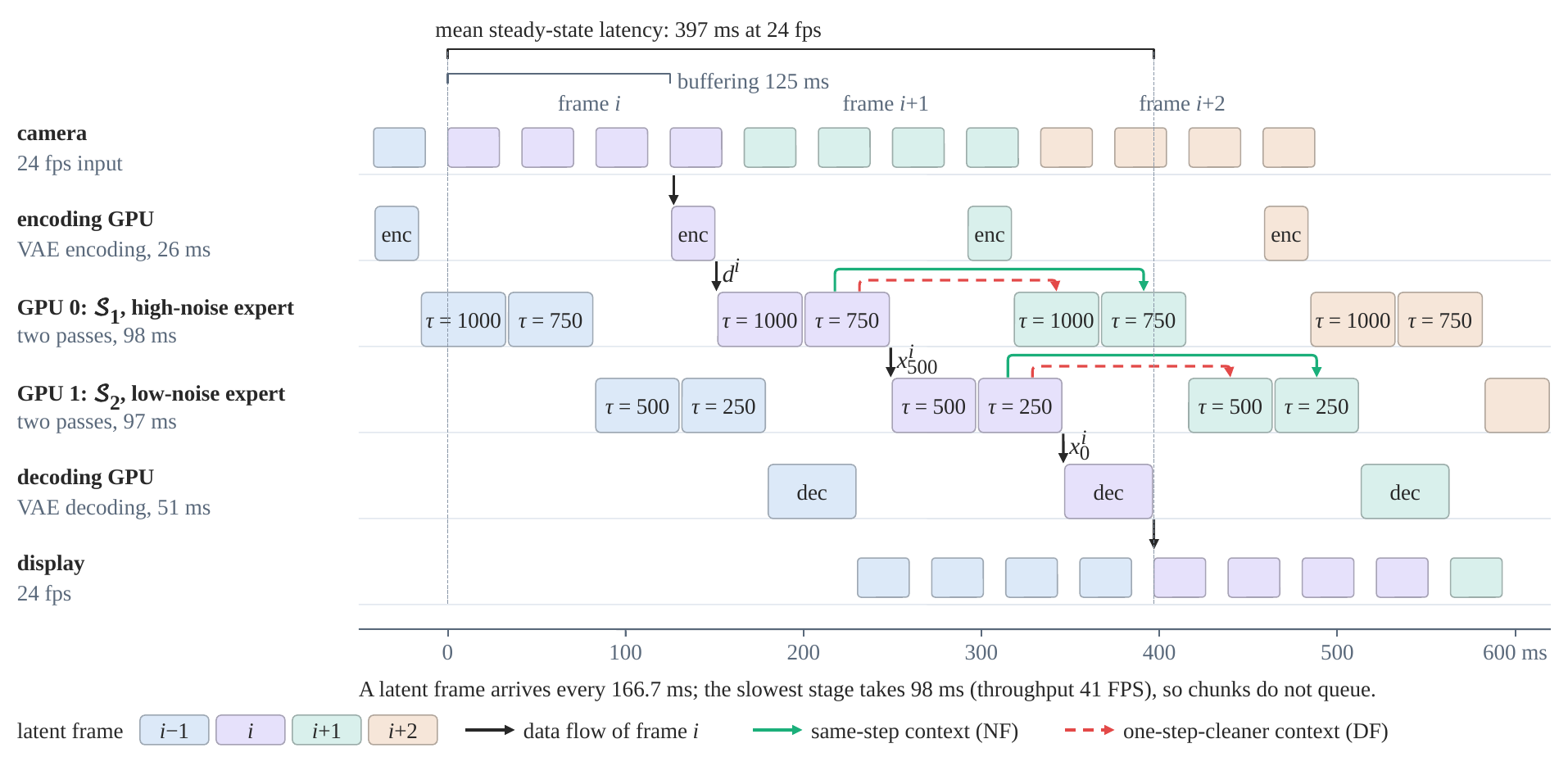}

  \caption{Four-GPU streaming pipeline at 24 fps, drawn to scale with the median stage times of Table~\ref{tab:efficiency_stages}. In steady state, four RGB frames form one latent frame. Encoding starts when the fourth arrives, 125\,ms after the first. The chunk passes through VAE encoding, $\mathcal{S}_1$ on GPU~0, $\mathcal{S}_2$ on GPU~1, and VAE decoding in sequence (272\,ms). The measured steady-state latency averages 397\,ms per frame at 24 fps. The 166.7\,ms interval between chunks exceeds the median bottleneck time (98\,ms). Green solid arrows mark same-step (NF) context and red dashed arrows mark one-step-cleaner (DF) context, both from frame~$i$ to frame~$i+1$ (Eq.~\eqref{eq:slf}). These arrows show dependencies on non-sink window frames. GPU~1 also reads $d^{i}$. Only latents such as $x^{i}_{500}$ cross GPUs, never key--value caches.}
  \label{fig:pipeline_timeline}
\end{figure}

We deploy the four-step model on four NVIDIA RTX PRO 6000 Blackwell Workstation Edition GPUs. The causal VAE encoder and decoder each have a dedicated GPU and maintain separate feature caches across chunks. Within the DiT pipeline, GPU~0 runs $\mathcal{S}_1$ on frame $i$ while GPU~1 runs $\mathcal{S}_2$ on frame $i-1$ (Fig.~\ref{fig:pipeline_timeline}). Both stages read the same time-aligned driving latent $d^i$. Each chunk passes through VAE encoding, four DiT passes with one latent transfer, and VAE decoding. The stages overlap across chunks. Section~\ref{sec:exp_efficiency} reports their timings and the resulting throughput and latency.

We process each long video as one stream, one latent frame at a time, using $w=4$ and timesteps $(1000,750,500,250)$. Besides the reference, the DiT key--value cache holds the sink $x^1$ and the preceding target frames in $\mathcal{W}_i$. Temporal RoPE indices are reassigned within each attention span, so neither the cache size nor the indices grow with stream length (Sec.~\ref{sec:dsaa}). Selected DiT matrix multiplications use FP8~\citep{micikevicius2022fp8}. VAE encoding and decoding and the attention key--value caches use BF16~\citep{kalamkar2019bfloat16}. Output videos have resolution $480\times832$ and a playback frame rate of 24 fps.

\section{Experiments}
\label{sec:experiments}

\subsection{Evaluation Setup}
\label{sec:exp_setup}

\subsubsection{Benchmarks}
\label{sec:benchmark}

The short- and long-video benchmarks each contain 100 source video--reference image pairs. Short clips come mainly from CoinVE-Bench~\citep{long2026coinve}, TalkVid~\citep{chen2025talkvid}, and FiVE-Bench~\citep{li2025five}. Long clips come mainly from LongV2VBench~\citep{joyai2026}, TalkVid, and a long-dance collection; 35 TalkVid clips last about a minute each. Both sets span five replacement types, three motion levels, and four framings.

Each case asks a method to replace the performer while preserving the performance and scene. References include TalkVid and OmniDance~\citep{yang2026omnidance} frames, their stylized variants, and images with body-shape or head edits, and the four framings range from head close-ups to full-body views.

\begin{figure}[!htbp]
  \centering

  \includegraphics[width=\linewidth]{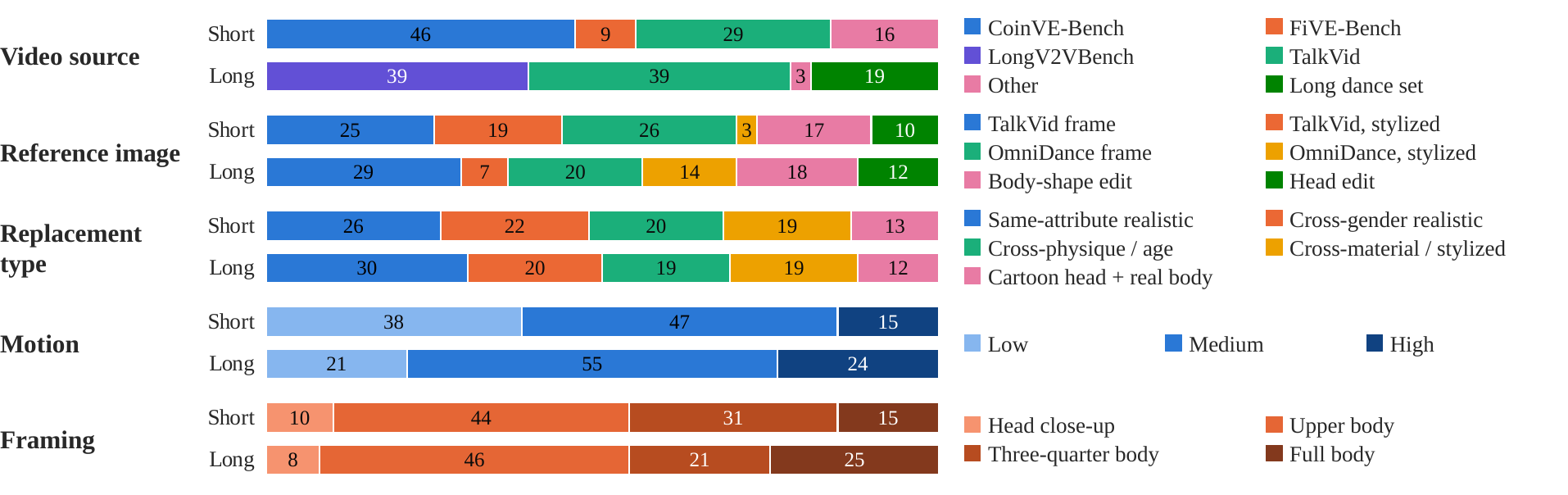}

  \caption{Composition of the short-video benchmark (Short, 100 cases) and the long-video benchmark (Long, 100 streams). Each row shows one attribute. The numbers are case counts and, with 100 cases per benchmark, also percentages. In the long-video benchmark, TalkVid includes 35 long clips of about 60\,s. Table~\ref{tab:benchmark_composition} lists the exact counts.}
  \label{fig:benchmark}
\end{figure}

Table~\ref{tab:benchmark_composition} lists the counts behind Fig.~\ref{fig:benchmark}, with 100 cases per attribute in each set. The figure combines the two TalkVid groups in the long set into 39 cases. The table separately lists the 35 long clips of about 60\,s.

\begin{table}[!htbp]
\centering

\caption{Composition of the short-video benchmark (100 cases) and the long-video benchmark (100 streams). The counts of each attribute sum to 100.}
\label{tab:benchmark_composition}
\small
\setlength{\tabcolsep}{4pt}
\renewcommand{\arraystretch}{1.05}
\begin{tabular*}{0.485\linewidth}[t]{@{}l@{\extracolsep{\fill}}rr@{}}
\toprule
\textit{Video source} & Short & Long \\
\midrule
CoinVE-Bench~\citep{long2026coinve} & 46 & 0 \\
FiVE-Bench~\citep{li2025five} & 9 & 0 \\
LongV2VBench~\citep{joyai2026} & 0 & 39 \\
TalkVid~\citep{chen2025talkvid} & 29 & 4 \\
TalkVid, long clips (about 60\,s) & 0 & 35 \\
Other & 16 & 3 \\
Long dance set & 0 & 19 \\
\addlinespace[0.5ex]
\multicolumn{3}{@{}l}{\textit{Reference image}} \\
TalkVid frame & 25 & 29 \\
Stylized TalkVid frame & 19 & 7 \\
OmniDance frame~\citep{yang2026omnidance} & 26 & 20 \\
Stylized OmniDance frame & 3 & 14 \\
Body-shape edit & 17 & 18 \\
Head edit & 10 & 12 \\
\bottomrule
\end{tabular*}\hfill
\begin{tabular*}{0.485\linewidth}[t]{@{}l@{\extracolsep{\fill}}rr@{}}
\toprule
\textit{Replacement type} & Short & Long \\
\midrule
Realistic, same attributes & 26 & 30 \\
Cross-gender, realistic & 22 & 20 \\
Cross-physique or cross-age & 20 & 19 \\
Cross-material or stylized & 19 & 19 \\
Cartoon head on a real body & 13 & 12 \\
\addlinespace[0.5ex]
\multicolumn{3}{@{}l}{\textit{Motion}} \\
Low & 38 & 21 \\
Medium & 47 & 55 \\
High & 15 & 24 \\
\addlinespace[0.5ex]
\multicolumn{3}{@{}l}{\textit{Framing}} \\
Head close-up & 10 & 8 \\
Upper body & 44 & 46 \\
Three-quarter body & 31 & 21 \\
Full body & 15 & 25 \\
\bottomrule
\end{tabular*}
\end{table}

\paragraph{Categories and annotation}
We use Qwen3-VL-Plus~\citep{bai2025qwen3vl} to label each video's motion magnitude and the fraction of the frame occupied by the person as low, medium, or high.
We sample different reference images from five categories (talking-head, stylized, dance, cross-body-shape, and head-edit) and pair them according to the distributions of the two labels.
All Sync-C/D cases use reference images of real people. The evaluation reference images are disjoint from the training reference-image pool.

\paragraph{Case selection}
Sync-C/D use 20 TalkVid cases in the short set, all talking-head clips with audio. The Sync-C/D cases in each benchmark come from TalkVid. The other source videos are collected separately from the training data.

\FloatBarrier
\subsubsection{Baselines and inference settings}
\label{sec:baseline-settings}

We evaluate three streaming baselines on both benchmarks. We run the open-source JoyAI-Video-Edit~\citep{joyai2026} (JoyAI) in its image-and-video-to-video (IV2V) mode and access XMax-X2.0~\citep{xmax2026x2} (XMax) through its closed-source API. Appendix~\ref{sec:streaming-prompts} gives the fixed replacement instructions for JoyAI and XMax. Vidu S2 Editing~\citep{zhang2026vidus2} supports character replacement in a live video stream using a reference image.

The short-video benchmark also includes three offline baselines. We use the 5B instruction-and-reference checkpoint of Kiwi-Edit~\citep{lin2026kiwiedit}, the Bernini-R-1.3B renderer~\citep{bernini2026} that initializes our streaming model, and the public pretrained VINO checkpoint~\citep{chen2026vino} in its \texttt{tiv2v} mode. All methods receive the same source video and reference image for a given case. Table~\ref{tab:method_settings} lists the configurations for the three offline baselines, JoyAI, XMax, and \modelname{}. For each of these configurations, we generate one output per case.

\begin{table}[!htbp]
\centering

\caption{Short-video inference settings for the three offline baselines, JoyAI, XMax, and \modelname{}. Sampling steps are counted per chunk for streaming methods. Resolution and frame rate refer to the output videos, and resolution is given as short side $\times$ long side. These are our benchmark runs, so they can differ from the reported or deployment operating points in Table~\ref{tab:efficiency}. The three offline baselines share the preprocessing, seed 42, and 25 fps output described in Sec.~\ref{sec:baseline-settings}, which also gives the checkpoints, input modes, and guidance settings. JoyAI-Video-Edit uses \texttt{joyai\_video\_edit\_dit\_0811.pth}. XMax-X2.0 is called through its API with model \texttt{x2.0}, quality \texttt{hd}, 25 fps, and \texttt{promptMode} set to \texttt{default}. Ours denotes \modelname{}. --: not disclosed.}
\label{tab:method_settings}
\small
\setlength{\tabcolsep}{8pt}

\begin{adjustbox}{max width=\linewidth}
\begin{tabular}{lccc}
\toprule
Method & Steps & Resolution & Frame rate (fps) \\
\midrule
\multicolumn{4}{l}{\textit{Offline Methods}} \\
Kiwi-Edit~\citep{lin2026kiwiedit} & 50 & $480\times832$ & 25 \\
Bernini-R-1.3B~\citep{bernini2026} & 40 & $480\times832$ & 25 \\
VINO~\citep{chen2026vino} & 50 & $480\times832$ & 25 \\
\midrule
\multicolumn{4}{l}{\textit{Streaming Methods}} \\
JoyAI-Video-Edit~\citep{joyai2026} & 2 & $480\times840$ & 25 \\
XMax-X2.0~\citep{xmax2026x2} & -- & $832\times1504$ & 25 \\
\textbf{Ours} & 4 & $480\times832$ & 24 \\
\bottomrule
\end{tabular}
\end{adjustbox}
\end{table}

\paragraph{Offline baselines}
The three offline baselines receive the same source clips and reference images, together with the English editing instruction of each benchmark pair, which differs across cases. Each offline baseline has access to the entire input segment of up to 81 frames, taken from the start of the video in chronological order. For shorter videos, we use a valid length satisfying each model's frame-count constraint, without temporal padding. We resize while preserving aspect ratio and apply centered padding to obtain $832\times480$ landscape videos or $480\times832$ portrait videos (width $\times$ height). We fix the random seed to 42 for all three offline methods and save their outputs at 25 fps. The paragraphs below give the sampling and guidance settings of each method.

\paragraph{Kiwi-Edit}
We use Kiwi-Edit's 5B instruction + reference checkpoint with the source video, editing instruction, and reference image as inputs. We run 50 denoising steps with a guidance scale of 5.0.

\paragraph{Bernini-R}
We use the Bernini-R-1.3B checkpoint in \texttt{rv2v} guidance mode with 40 denoising steps. The video, reference-image, and text guidance weights are $\omega_{\mathrm{vid}}=1.25$, $\omega_{\mathrm{img}}=4.5$, and $\omega_{\mathrm{txt}}=4.0$, respectively. Although the public implementation defaults to 16 fps, we explicitly set both input-frame sampling and output saving to 25 fps. This generates outputs aligned frame by frame with the source clip, without additional frame-rate resampling or motion interpolation.

\paragraph{VINO}
We use VINO's public pretrained checkpoint for \texttt{tiv2v} editing, conditioned on the source video, reference image, and editing instruction. We run 50 denoising steps with a text guidance scale of 7.0, an image guidance scale of 3.0, and a timestep shift of 7.0.

\FloatBarrier
\subsubsection{Metrics and judge protocol}
\label{sec:judge-protocol}

Qwen3-VL-Plus~\citep{bai2025qwen3vl}, a multimodal large language model (MLLM), rates each output on six dimensions using integer scores from 1 to 5: Reference Fidelity (RF), Replacement Completeness (RC), Motion Fidelity (MF), Scene Preservation (SP), Temporal Stability (TS), and Visual Quality (VQ). Higher scores are better on all six dimensions. The evaluation program computes MLLM-Score as their unweighted mean. For Tables~\ref{tab:short_video_results} and~\ref{tab:long_video_results}, we average valid scores for each dimension over the corresponding 100-case benchmark. On 20 held-out TalkVid talking-head cases per benchmark, we compute SyncNet~\citep{chung2016out} confidence (Sync-C, higher is better) and distance (Sync-D, lower is better) against the source audio.

Sync-C and Sync-D are the SyncNet-based LSE-C and LSE-D of Wav2Lip~\citep{prajwal2020lip}. Since \modelname receives no audio, these scores measure how closely its mouth motion follows the source performance. We use both for relative comparisons.

\paragraph{Judge and inputs}
The judge receives the reference image, source video, and edited video, together with two texts. The first is the full generation prompt that the evaluated method received, given verbatim. The second is the task description of the benchmark pair, which only locates the person to replace. The judge is told not to treat it as visible evidence or as an extra generation requirement. The generation prompt differs by method. Appendix~\ref{sec:streaming-prompts} gives the instruction for \modelname{} and describes the fixed instructions for JoyAI and XMax. Kiwi-Edit, Bernini-R-1.3B, and VINO receive the English editing instruction of each benchmark pair, which differs across cases.

\paragraph{Judge settings}
The scores depend on the following settings.
\begin{itemize}

  \item \emph{Model version:} The judge model identifier is \texttt{qwen3-vl-plus}. The server-side model snapshot was not recorded, so we cannot rule out backend updates during scoring.

  \item \emph{Decoding:} Temperature is 0.01 and the maximum output length is 12000 tokens. No system message is used. Each request is a single multimodal user message. Each request of each output keeps one validated score, and repeated scores are not averaged.

  \item \emph{Request structure:} Each output is scored alone, not together with the outputs of other methods, and method names are hidden from the judge. Each output is scored with two independent requests. The main request presents the reference image, source video, and edited video in this order, and gives RF, RC, MF, TS, and VQ. The scene request presents only the source and edited videos, without the reference image or the main request's answer, and gives the final SP. The program checks the two requests for contradicting evidence. If they contradict, both requests re-examine the original media, with at most one such round.

  \item \emph{Rubric:} All dimensions share five integer anchors: 1, the dimension fails completely or matches only marginally; 2, partial match with frequent mismatch in main features or large regions; 3, broadly matching with clearly visible repeated or persistent problems; 4, good overall with only slight, brief, local problems; 5, highly consistent within the visible evidence with no obvious problem and quality no lower than the source. Reference fidelity and temporal stability have additional dimension-specific anchors. Zero and fractional scores are not allowed. The judge must ground each score in observed evidence, and the six dimensions are scored independently.

  \item \emph{Output and parsing:} The judge returns JSON that follows a fixed schema, with the six integer scores and per-region evidence. When structure or consistency validation fails, the program returns the validation error and the previous reply and asks the judge to re-examine the original media and output complete JSON, with at most three attempts per request. The program never fills in, rounds, or caps scores by diagnostic tags.

  \item \emph{Refusals and failures:} Requests that still fail after these attempts, are refused by content moderation, or have unreadable media are kept as failure records. They are not scored as zero and are excluded from the means. Outputs with failed replacement are scored as usual, and the failure shows up in RF and RC.

  \item \emph{Video preprocessing:}
  Before upload, the source and edited videos are resampled to a fixed 2\,fps time axis, keeping at most the first 180\,s.
  Spatially, each video is assigned an aspect-ratio bucket with a target area of $480\times832$ and sides aligned to multiples of 24, scaled to cover the bucket, center-cropped, resampled bilinearly, and encoded with H.264~\citep{wiegand2003overview} at CRF 32. The reference image is passed as the original file.
\end{itemize}

\paragraph{Disclosure and caveats}
The recorded main image-screening batch for our training data (Sec.~\ref{sec:data-filtering}) uses Qwen3-VL-Plus~\citep{bai2025qwen3vl}, the same model as the judge. This image review checks anatomy, scene integration, identity and appearance fidelity to the original references, and background, handheld objects, and spatial relations between the edited images. These properties overlap with some dimensions scored by the judge. This image filter and the judge may thus share biases, and the judge may favor outputs that resemble the filtered training data. MF and SP can also reward incomplete replacement, because an output that leaves the source performer largely unchanged still preserves the source motion and scene. We therefore read MF and SP together with RF and RC.

\FloatBarrier
\subsection{Short-Video Comparison}
\label{sec:exp_main}

Among the seven methods in Table~\ref{tab:short_video_results}, \modelname{} leads on MLLM-Score (4.397), followed by XMax (4.300) and Vidu S2 Editing (4.199). Vidu S2 Editing ranks first in reference fidelity (3.707) and visual quality (4.061). \modelname{} leads on replacement completeness (4.930 vs.\ 4.920 for XMax), scene preservation (4.840), and lip sync (Sync-C 1.008, Sync-D 12.149).

\begin{table}[!htbp]
\centering

\caption{Short-video results on 100 cases (20 talking-head cases for Sync-C/D). MLLM-Score averages six dimensions. Bold and underlining mark the best and second-best distinct displayed values.}
\label{tab:short_video_results}
\setlength{\tabcolsep}{3pt}
\renewcommand{\arraystretch}{1.1}
\resizebox{\textwidth}{!}{%
\begin{tabular}{l*{9}{c}}
\toprule
\textbf{Method}
& Sync-C $\uparrow$
& Sync-D $\downarrow$
& \shortstack{Reference\\Fidelity $\uparrow$}
& \shortstack{Replacement\\Completeness $\uparrow$}
& \shortstack{Motion\\Fidelity $\uparrow$}
& \shortstack{Scene\\Preservation $\uparrow$}
& \shortstack{Temporal\\Stability $\uparrow$}
& \shortstack{Visual\\Quality $\uparrow$}
& MLLM-Score $\uparrow$ \\
\midrule

\multicolumn{10}{l}{\textit{Offline Methods}} \\

Kiwi-Edit~\citep{lin2026kiwiedit}
& 0.940 & 12.616
& 1.960 & 2.970 & 4.690 & 2.880
& 3.000 & 3.120 & 3.103 \\

Bernini-R-1.3B~\citep{bernini2026}
& 0.773 & 13.243
& 3.060 & 4.310 & \underline{4.990} & 3.650
& 3.690 & 3.870 & 3.928 \\

VINO~\citep{chen2026vino}
& 0.888 & 12.810
& 3.310 & 4.460 & 4.910 & 2.070
& \textbf{4.140} & \underline{3.990} & 3.813 \\

\midrule
\multicolumn{10}{l}{\textit{Streaming Methods}} \\

JoyAI-Video-Edit~\citep{joyai2026}
& \underline{0.950} & 12.560
& 2.230 & 3.160 & \textbf{5.000} & \underline{4.690}
& 3.490 & 3.660 & 3.705 \\

XMax-X2.0~\citep{xmax2026x2}
& 0.920 & \underline{12.458}
& 3.530 & \underline{4.920}
& \textbf{5.000} & 4.580
& 3.830 & 3.940 & \underline{4.300} \\

Vidu S2 Editing~\citep{zhang2026vidus2}
& 0.931 & 12.495
& \textbf{3.707} & 4.909
& \textbf{5.000} & 3.495
& \underline{4.020} & \textbf{4.061} & 4.199 \\

\textbf{Ours}
& \textbf{1.008} & \textbf{12.149}
& \underline{3.670} & \textbf{4.930}
& \textbf{5.000} & \textbf{4.840}
& 3.950 & \underline{3.990} & \textbf{4.397} \\

\bottomrule
\end{tabular}%
}
\end{table}

\begin{figure}[!htbp]
  \centering

  \includegraphics[width=\linewidth]{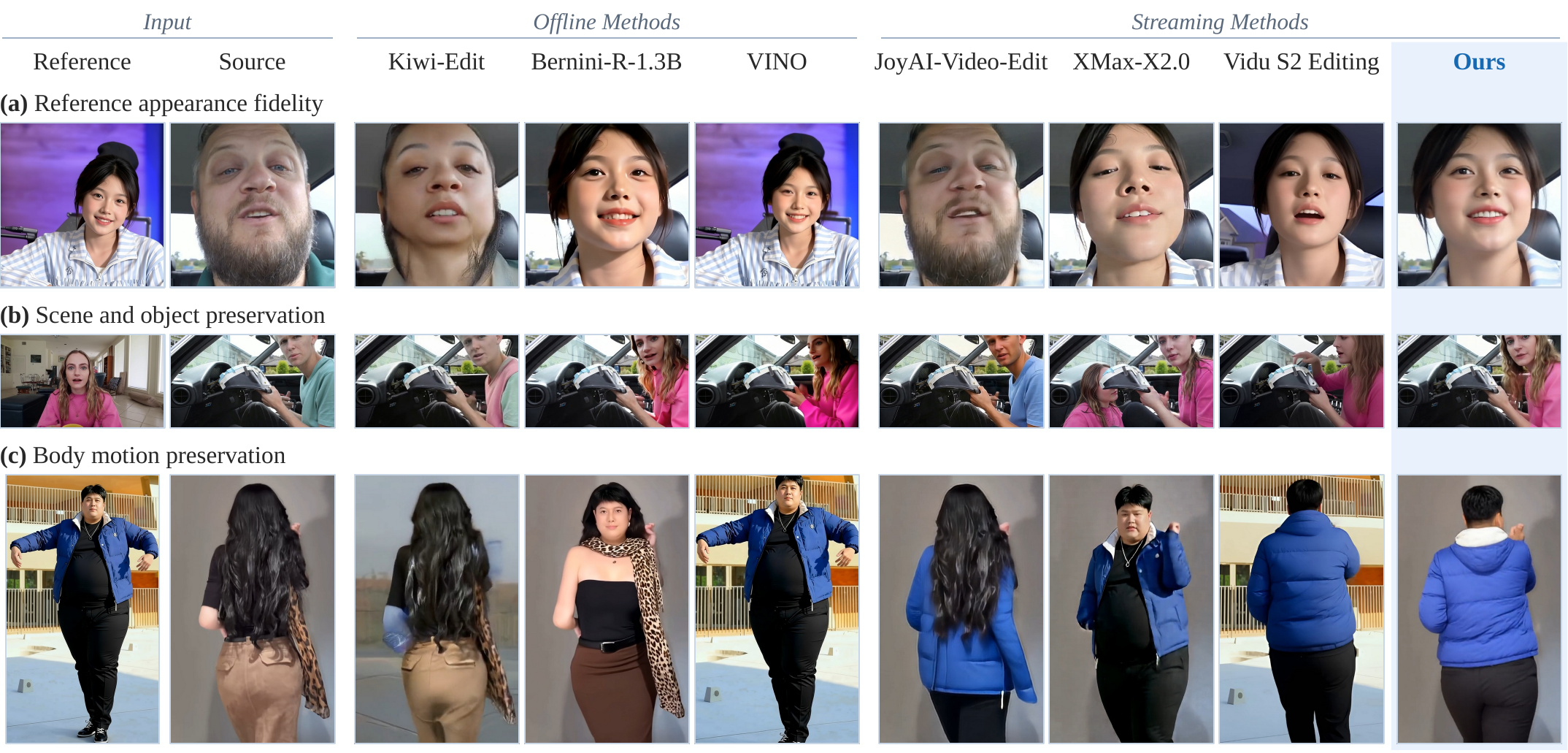}

  \caption{Qualitative comparison on the short-video benchmark. Each row shows the reference, a source frame, and outputs from all seven methods with a common crop. The Vidu S2 Editing column shows the first output frame of each clip. Ours (\modelname) keeps the reference identity in (a), the scene in (b), and the back view in (c).}
  \label{fig:qualitative}
\end{figure}

\begin{figure}[!htbp]
  \centering

  \includegraphics[width=\linewidth]{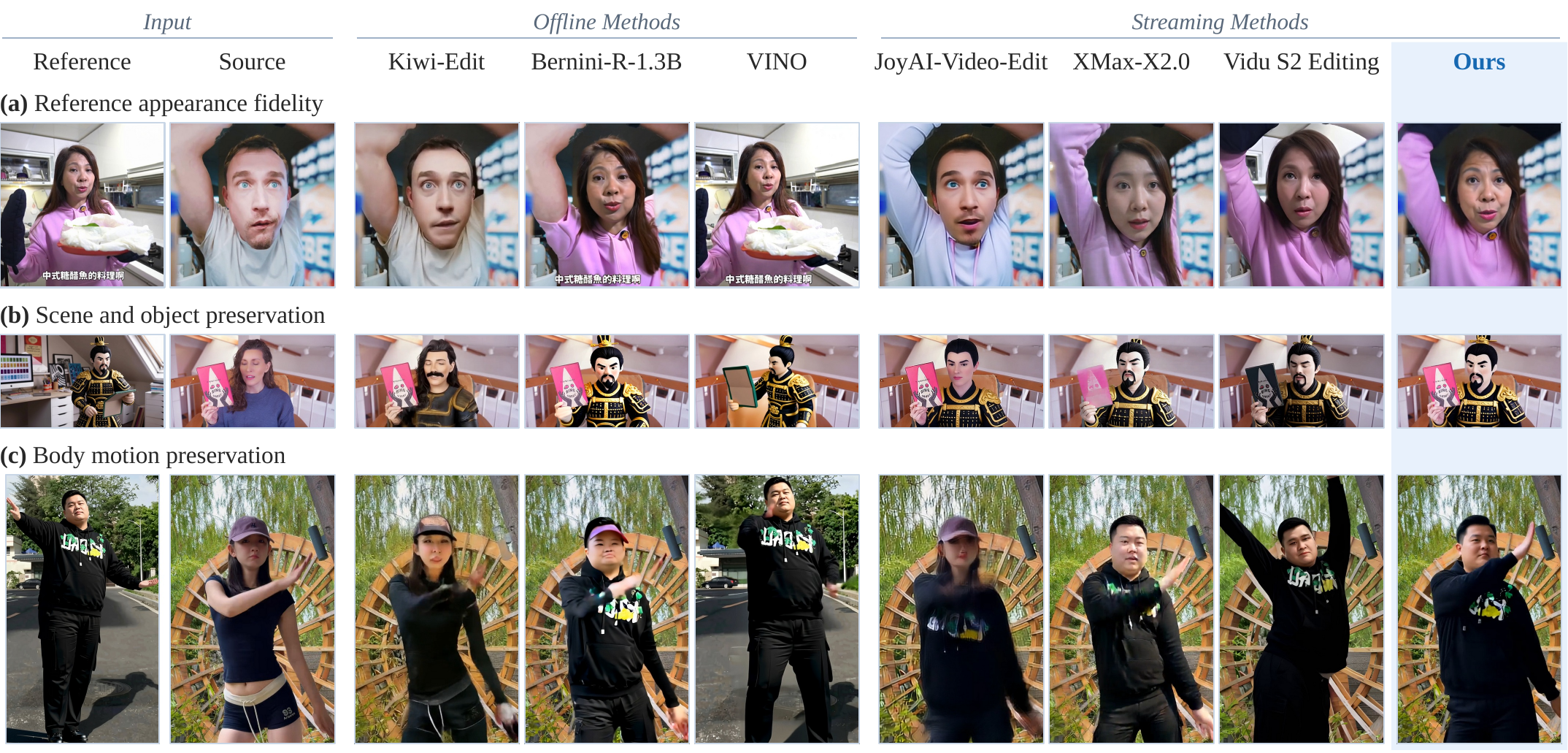}

  \caption{Additional short-video cases with the layout of Fig.~\ref{fig:qualitative}. Vidu S2 Editing shows each clip's first output frame. In (a), Kiwi-Edit leaves the performer unchanged, JoyAI retains the source face, XMax generates a different face, Bernini-R copies the subtitle, and VINO reproduces the reference image. In (b), Vidu S2 Editing changes the pink book cover to a dark one, VINO replaces the book with a tablet, and XMax makes it translucent. In (c), Kiwi-Edit and JoyAI retain the source face, Bernini-R keeps the cap, VINO keeps the reference scene, and JoyAI blurs the arms and face. Ours replaces the performer in all three cases but transfers the oven mitt in (a) and raises the hand too high in (c).}
  \label{fig:qualitative_more}
\end{figure}

Figures~\ref{fig:qualitative} and~\ref{fig:qualitative_more} compare all seven methods on six short-video cases, two for each of three human-study criteria.

In these cases, Kiwi-Edit and JoyAI often keep the source performer's face or hair, in line with their low RF and RC. VINO keeps the scene of the reference image in four of them, consistent with its lowest SP (2.070). Bernini-R-1.3B and XMax both turn a back-facing performer toward the camera. \modelname replaces the performer and keeps the scene in all six cases, but in one case it also transfers an oven mitt from the reference image.

In Fig.~\ref{fig:qualitative}, Kiwi-Edit produces a different face in (a), and XMax-X2.0 adds a second person in (b).

\FloatBarrier
\subsection{Long-Video Streaming}
\label{sec:exp_long}

On the long-video benchmark (Table~\ref{tab:long_video_results}), \modelname{} has the highest full-clip MLLM-Score (4.372), followed by XMax (4.205), Vidu S2 Editing (4.136), and JoyAI (3.412). All four streaming methods score 5.000 on motion fidelity on both benchmarks. Vidu S2 Editing leads on long-video reference fidelity (3.588), followed by \modelname{} (3.570). Scene preservation ranges from 3.526 for Vidu S2 Editing to 4.740 for \modelname{}. On the 20 long talking-head cases, \modelname{} scores 0.472 higher than XMax on Sync-C and 0.596 lower on Sync-D.

\begin{table}[!htbp]
\centering

\caption{Quantitative comparison of four streaming methods on the 100-case long-video benchmark. Sync-C/D use the 20 talking-head cases. Notation follows Table~\ref{tab:short_video_results}.}
\label{tab:long_video_results}
\setlength{\tabcolsep}{3pt}
\renewcommand{\arraystretch}{1.1}
\resizebox{\textwidth}{!}{%
\begin{tabular}{l*{9}{c}}
\toprule
\textbf{Method}
& Sync-C $\uparrow$
& Sync-D $\downarrow$
& \shortstack{Reference\\Fidelity $\uparrow$}
& \shortstack{Replacement\\Completeness $\uparrow$}
& \shortstack{Motion\\Fidelity $\uparrow$}
& \shortstack{Scene\\Preservation $\uparrow$}
& \shortstack{Temporal\\Stability $\uparrow$}
& \shortstack{Visual\\Quality $\uparrow$}
& MLLM-Score $\uparrow$ \\
\midrule

JoyAI-Video-Edit~\citep{joyai2026}
& 0.632 & 13.480
& 1.960 & 2.770 & \textbf{5.000} & 3.990
& 3.250 & 3.500 & 3.412 \\

XMax-X2.0~\citep{xmax2026x2}
& \underline{0.843} & \underline{13.053}
& 3.490 & \underline{4.860}
& \textbf{5.000} & \underline{4.120}
& 3.710 & 4.050
& \underline{4.205} \\

Vidu S2 Editing~\citep{zhang2026vidus2}
& 0.451 & 13.618
& \textbf{3.588} & 4.825
& \textbf{5.000} & 3.526
& \underline{3.804} & \underline{4.072} & 4.136 \\

\textbf{Ours}
& \textbf{1.315} & \textbf{12.457}
& \underline{3.570} & \textbf{4.920}
& \textbf{5.000} & \textbf{4.740}
& \textbf{3.890} & \textbf{4.110} & \textbf{4.372} \\

\bottomrule
\end{tabular}%
}
\end{table}

\FloatBarrier
\subsection{Inference Efficiency}
\label{sec:exp_efficiency}

We report steady-state throughput, the rate at which output frames leave the pipeline once it is full. We time it after warm-up with prepared input frames, from the start of VAE encoding to the end of VAE decoding. Input-file decoding, additional super-resolution, and MP4 packaging are excluded. \modelname runs at 41 FPS, producing four RGB frames (one latent frame) every 98\,ms, the time of its slowest stage. This rate excludes the pipeline fill at the start of a clip, which lowers the average over short clips such as the 81-frame clips timed by JoyAI-Video-Edit~\citep{joyai2026}. The 24 fps playback rate is a property of the stream, not of the model.

The median stage times on the live deployment (Table~\ref{tab:efficiency_stages}) are 26\,ms for VAE encoding, 98 and 97\,ms for the two DiT stages, and 51\,ms for VAE decoding. Each DiT stage runs two forward passes of about 49\,ms, and the latent transfer between the DiT GPUs takes under 1\,ms. A chunk passes through these stages one after another, so its processing latency is their sum, about 272\,ms. Pipelining overlaps different chunks and raises throughput but does not shorten this path. For a stream captured and played at 24 fps, the first frame of a chunk also waits three frame intervals (125\,ms) for the rest of the chunk. With output frames released at the input rate, steady-state latency averaged 397\,ms per frame across repeated runs. This measurement includes frame buffering and excludes input decoding, super-resolution, MP4 packaging, and network transfer. The median bottleneck time (98\,ms) is below the 166.7\,ms interval between incoming chunks.

\begin{table}[!htbp]
\centering

\caption{Inference throughput (FPS). $^{\dagger}$Published results on different hardware, resolutions, and tasks. XMax-X2.0 was measured in~\citep{joyai2026}. --: not reported.}
\label{tab:efficiency}

\small
\setlength{\tabcolsep}{3.5pt}

\begin{adjustbox}{max width=\linewidth}
\begin{tabular}{@{}lcccc@{}}
\toprule
Method & GPUs & Resolution & Steps & Throughput $\uparrow$ \\
\midrule
\multicolumn{5}{l}{\textit{Streaming methods, reported by the cited papers}} \\
JoyAI-Video-Edit$^{\dagger}$~\citep{joyai2026} & $1\times$B200 & $720\times1280$ & 2 & 30.19 \\
EditaLive$^{\dagger}$~\citep{li2026editalive} & $1\times$H100 & $384\times672$ & 2 & 14.47 \\
EditStream$^{\dagger}$~\citep{editstream2026} (T2V) & $1\times$H100 & $1280\times704$ & 4 & 10.56 \\
XMax-X2.0$^{\dagger}$~\citep{xmax2026x2} & -- & $832\times1440$ & -- & 20.90 \\
\midrule
\modelname{} (ours) & $4\times$RTX PRO 6000 & $480\times832$ & 4 & 41 \\
\bottomrule
\end{tabular}
\end{adjustbox}
\end{table}

\begin{table}[!htbp]
\centering
\caption{Timing of \modelname{} on four RTX PRO 6000 GPUs. Stage times are medians per four-frame chunk. Per-frame latency includes input buffering at 24 fps.}
\label{tab:efficiency_stages}
\small

\begin{adjustbox}{max width=\linewidth}
\begin{tabular}{@{}lr@{}}
\toprule
Component & Time (ms) \\
\midrule
VAE encoding & 26 \\
DiT $\mathcal{S}_1$ ($\tau=1000, 750$) & 98 \\
DiT $\mathcal{S}_2$ ($\tau=500, 250$) & 97 \\
VAE decoding & 51 \\
\midrule
Processing path (sum of stage medians) & ${\approx}272$ \\
Input buffering (three frame intervals) & 125 \\
\textbf{Mean steady-state latency per frame} & \textbf{397} \\
\bottomrule
\end{tabular}
\end{adjustbox}
\end{table}

For reference, Table~\ref{tab:efficiency} lists published throughput on each system's hardware and resolution. JoyAI-Video-Edit reports 30.19 FPS at $720\times1280$, and its authors measure XMax-X2.0 at 20.90 FPS at $832\times1440$~\citep{joyai2026}. EditaLive reports 14.47 FPS at $384\times672$~\citep{li2026editalive}, and EditStream reports 10.56 FPS for text-to-video generation at $1280\times704$~\citep{editstream2026}. These are reported operating points on different hardware and tasks, not a controlled comparison, and they differ from our benchmark runs (Table~\ref{tab:method_settings}).

\FloatBarrier
\subsection{Ablation Studies}
\label{sec:exp_ablation}

\paragraph{Context rule}
With 6000 DMD steps in both settings, SLF outperforms NF~\citep{zhen2026soulxliveact} on MLLM-Score (4.307 vs.\ 3.609) and temporal stability (3.840 vs.\ 3.015; Table~\ref{tab:ablation_ctft}). The insets in Fig.~\ref{fig:nf_flicker} show clearer white sleeve stripes under SLF.

\begin{table}[!htbp]
\centering

\caption{Neighbor Forcing (NF) vs.\ Stage-Local Forcing (SLF) with DMD alone, and the effect of CTFT under SLF. All rows use the same 1.3B initialization and 6000 training steps. Scores cover 100 short-video cases (20 talking-head cases for Sync-C; Sec.~\ref{sec:exp_setup}). The final row reproduces scores from Table~\ref{tab:short_video_results}.}
\label{tab:ablation_ctft}
\small
\setlength{\tabcolsep}{4pt}
\renewcommand{\arraystretch}{1.1}
\begin{adjustbox}{max width=\linewidth}
\begin{tabular}{@{}lccccccccc@{}}
\toprule
\shortstack[l]{Inference\\rule} & \shortstack{CTFT / DMD\\steps} & Sync-C $\uparrow$ & RF $\uparrow$ & RC $\uparrow$ & MF $\uparrow$ & SP $\uparrow$ & TS $\uparrow$ & VQ $\uparrow$ & \shortstack{MLLM-\\Score $\uparrow$} \\
\midrule
NF & 0 / 6000 & 0.909 & 2.835 & 3.176 & \underline{4.910} & 4.422 & 3.015 & 3.297 & 3.609 \\
SLF & 0 / 6000 & \underline{0.932} & \underline{3.540} & \underline{4.870} & \textbf{5.000} & \underline{4.660} & \underline{3.840} & \underline{3.930} & \underline{4.307} \\
SLF (Ours) & 4000 / 2000 & \textbf{1.008} & \textbf{3.670} & \textbf{4.930} & \textbf{5.000} & \textbf{4.840} & \textbf{3.950} & \textbf{3.990} & \textbf{4.397} \\
\bottomrule
\end{tabular}
\end{adjustbox}
\end{table}

\begin{table}[!htbp]
\centering

\caption{Effect of the training data of the 1.3B streaming model on the 100-case short-video benchmark. Both rows use the final schedule (4000 CTFT and 2000 DMD steps). $\mathcal{D}_0$: 60K filtered round-0 triplets. 14B, $T{=}3$: targets generated by \offlinemodelname{} after three generate--filter--retrain rounds. Ours reuses scores from Table~\ref{tab:short_video_results}. Abbreviations follow Table~\ref{tab:ablation_ctft}.}
\label{tab:ablation_data}
\small
\setlength{\tabcolsep}{4pt}
\renewcommand{\arraystretch}{1.1}
\begin{adjustbox}{max width=\linewidth}
\begin{tabular}{@{}lcccccccc@{}}
\toprule
Training data & Sync-C $\uparrow$ & RF $\uparrow$ & RC $\uparrow$ & MF $\uparrow$ & SP $\uparrow$ & TS $\uparrow$ & VQ $\uparrow$ & MLLM-Score $\uparrow$ \\
\midrule
$\mathcal{D}_0$ & 0.885 & 3.440 & 4.750 & \textbf{5.000} & 4.490 & 3.790 & 3.840 & 4.218 \\
14B, $T{=}3$ (Ours) & \textbf{1.008} & \textbf{3.670} & \textbf{4.930} & \textbf{5.000} & \textbf{4.840} & \textbf{3.950} & \textbf{3.990} & \textbf{4.397} \\
\bottomrule
\end{tabular}
\end{adjustbox}
\end{table}

\paragraph{Cross-Timestep Fine-Tuning}
With SLF, 4000 CTFT steps followed by 2000 DMD steps yield an MLLM-Score of 4.397, up from 4.307 for DMD alone (Table~\ref{tab:ablation_ctft}). Section~\ref{sec:training-config} gives the generator-update counts.

\paragraph{Training data}
With the training schedule fixed, MLLM-Score rises from 4.218 when CTFT uses the 60K filtered round-0 triplets ($\mathcal{D}_0$) to 4.397 when it uses triplets with target videos generated by the final 14B teacher (Table~\ref{tab:ablation_data}). Scene preservation shows the largest change, from 4.490 to 4.840.

\FloatBarrier
\subsection{Human Evaluation}
\label{sec:exp_human_evaluation}

We compare \modelname{}, Vidu S2 Editing, XMax, and JoyAI in a blind preference study. Raters judge motion and scene preservation against the source video and character appearance against the reference image.

\paragraph{Evaluation setup}
We pair one clip from each of 40 source videos with its target reference image. The clips cover realistic and stylized characters and include high-motion performances. Of the 160 outputs, 152 cover the full 3.24-second viewing window and eight are shorter (Table~\ref{tab:exp_human_completion}). Raters assess the footage available for each output, including clips with blur, deformation, or freezing.

Each of the 20 raters evaluates all 40 clips, giving 800 rater--clip assessments. The interface shows the source video, the reference image, and one anonymized output from each of the four methods. Task order and output positions are randomized. The videos play synchronously without audio. For each criterion, raters can choose one favorite, select joint favorites, or mark all four outputs as equivalent. They can select \emph{Unable to judge} and give a reason when the relevant movement or character feature is unclear.

\begin{table}[!htbp]
  \centering

  \caption{Coverage of the 3.24-second viewing window for 40 outputs per method. Complete outputs are playable throughout the window. Partial outputs are playable for a shorter duration. Missing outputs contain no playable footage.}
  \label{tab:exp_human_completion}
  \small
  \begin{tabular*}{\linewidth}{@{\extracolsep{\fill}}lrrr@{}}
    \toprule
    Method & Complete & Partial & Missing \\
    \midrule
    \modelname{} & 39 & 1 & 0 \\
    JoyAI & 39 & 1 & 0 \\
    XMax & 38 & 2 & 0 \\
    Vidu S2 Editing & 36 & 4 & 0 \\
    \midrule
    Total & 152 & 8 & 0 \\
    \bottomrule
  \end{tabular*}
\end{table}

\paragraph{Evaluation criteria}
Raters judge body motion by whether poses, gestures, and timing follow the source, and mouth motion and expression by their temporal alignment with the visible source performance. Reference appearance fidelity is judged against the target image, including character features, clothing, and accessories. Scene and object preservation concerns the background, objects, and spatial relationships, while temporal stability concerns identity drift, texture flicker, and abrupt structural changes. Overall preference is rated separately as the primary metric.

\paragraph{Statistical analysis}
For clip $q$ and criterion $k$, let $S_{rqk}$ denote the methods selected by rater $r$, and let $\mathcal{R}_{qk}$ contain raters who expressed a preference or marked a tie. Each eligible response contributes one vote, split equally among the selected methods. Marking all four outputs as equivalent gives each method a quarter vote. We exclude \emph{Unable to judge} responses. We first compute each method's share within a clip, then average over eligible clips with equal weight,
\begin{equation}
\begin{aligned}
 p_{qmk}&=\frac{1}{|\mathcal{R}_{qk}|}\sum_{r\in\mathcal{R}_{qk}}
 \frac{\mathbf{1}[m\in S_{rqk}]}{|S_{rqk}|},\\
 P_{mk}&=\frac{1}{|\mathcal{Q}_{k}|}\sum_{q\in\mathcal{Q}_{k}}p_{qmk},
\end{aligned}
 \label{eq:exp_human_preference}
\end{equation}
where $\mathcal{Q}_{k}$ contains clips with at least one eligible response. The first-choice share for method $m$, expressed as a percentage, is $100P_{mk}$.

\begin{figure}[H]
  \centering

  \includegraphics[width=\linewidth]{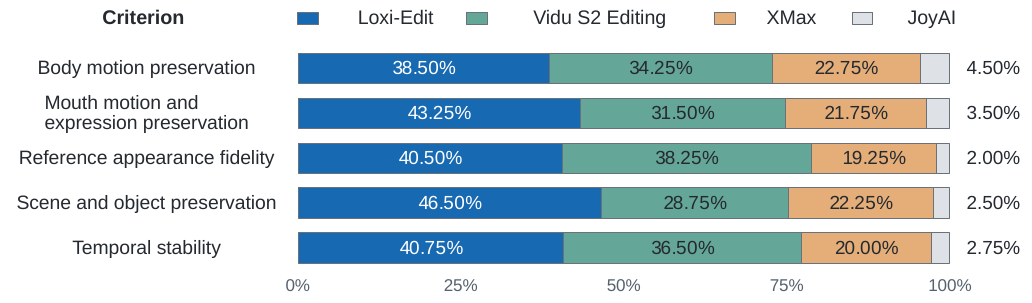}
  \caption{First-choice shares for the five human-evaluation criteria. Tied favorites split one vote equally, and eligible clips receive equal weight. Table~\ref{tab:exp_human_results} reports overall preference.}
  \label{fig:exp_human_preference}
\end{figure}

\paragraph{Results}
Overall first-choice shares were 41.67\% for \modelname{}, 36.46\% for Vidu S2 Editing, 20.83\% for XMax, and 1.04\% for JoyAI (Table~\ref{tab:exp_human_results}). For reference appearance fidelity, \modelname{} received 40.50\% of the vote and Vidu S2 Editing 38.25\% (Fig.~\ref{fig:exp_human_preference}).

\begin{table}[H]
  \centering

  \caption{Overall preference in the blind study of four streaming methods. Shares are computed over eligible clips using Eq.~\eqref{eq:exp_human_preference}.}
  \label{tab:exp_human_results}
  \small
  \begin{tabular*}{\linewidth}{@{\extracolsep{\fill}}lrrrr@{}}
    \toprule
    & \modelname{} & Vidu S2 Editing & XMax & JoyAI \\
    \midrule
    Overall first-choice share (\%) & \textbf{41.67} & 36.46 & 20.83 & 1.04 \\
    \bottomrule
  \end{tabular*}
\end{table}

\section{Limitations}
\label{sec:limitations}

\paragraph{Data}
Synthetic training targets are generated by the animators and, in later rounds, by \offlinemodelname.
Artifacts missed by the VLM filter can therefore enter the supervision, and data quality is bounded by these generators.
Synthetic conditioning videos may still differ in distribution from real test inputs.

\paragraph{System}
With the $w=4$ causal window, each frame sees at most three preceding latent frames (about twelve RGB frames) besides the sink.
Longer-range consistency therefore relies on the reference and the sink.
Because the VAE compresses time fourfold, four RGB frames must be buffered before the next latent frame is encoded.
This buffering adds three frame intervals (125\,ms at 24 fps) to the latency.
Pipelining raises throughput but neither removes this delay nor shortens the 272\,ms processing path (Sec.~\ref{sec:exp_efficiency}).
The measured deployment uses four RTX PRO 6000 GPUs, two for denoising and one each for encoding and decoding.
JoyAI-Video-Edit, EditaLive, and EditStream instead report single-GPU speeds~\citep{joyai2026,li2026editalive,editstream2026}.
The streaming model depends on Bernini-R-1.3B, and the offline data-generation model uses Bernini-R-14B.
We have not tested other backbone families.

\paragraph{Evaluation}
Both the MLLM judge and the recorded main image-screening batch for our training data use Qwen3-VL-Plus, so the judge may favor outputs resembling the filtered data (Sec.~\ref{sec:judge-protocol}).
Its MF and SP scores can also reward incomplete replacement.
We use Sync-C/D only for relative comparisons of lip synchronization.
Section~\ref{sec:exp_human_evaluation} discusses the scope of the human study.

\section{Conclusion}
\label{sec:conclusion}

\modelname restricts driving input to the time-aligned latent (DSAA), conditions each denoising step on the cleanest context its own pipeline stage holds (SLF), learns to use this context before distillation (CTFT), and trains on synthetic pairs that real footage cannot provide.
It runs at 41 FPS on four RTX PRO 6000 GPUs and achieves the highest MLLM-Score among streaming methods on both benchmarks: 4.397 on short videos and 4.372 on long videos.

\section{Ethics Statement}

This work develops reference-guided streaming character replacement, which swaps a live performer for the character in a reference image.
Its intended uses include live performance, interactive avatars, and real-time content creation.

Our research aims to advance video generation technology for creative and research applications. We acknowledge the potential ethical concerns associated with generative video models, including privacy, copyright, identity impersonation, and the misuse of synthetic content.
We recognize that video generation technologies may be misused to produce misleading or deceptive content, such as deepfakes and unauthorized identity manipulation.
Because \modelname replaces performers in live video, it could also be used to impersonate real people in live streams or video calls.
We encourage the responsible use of our method and discourage applications involving impersonation, misinformation, privacy violations, or other harmful purposes. Our work is intended to support legitimate research and creative applications while promoting the responsible development of generative AI technologies.

\clearpage
\phantomsection
\addcontentsline{toc}{section}{\refname}
\bibliographystyle{ieeenat_fullname}
\bibliography{References}

\clearpage
\appendix
\section{Prompts}
\label{sec:prompts}
Sections~\ref{sec:data-screening} and~\ref{sec:data-filtering} describe how the image-editing and review prompts are used. The benchmark judge follows the protocol in Sec.~\ref{sec:judge-protocol}.

\subsection{Streaming Replacement Instructions}
\label{sec:streaming-prompts}

\paragraph{\modelname}
The streaming model receives the following fixed instruction as $c_{\text{text}}$.
\begin{promptbox}{Instruction}
You are a helpful assistant specialized in video editing with reference. Replace the person in the video with the person (including cartoon and animal characters) in the reference image. Maintain the character's appearance, clothing, skin, hair or fur, and the overall visual style from the reference image.
\end{promptbox}

\paragraph{Streaming baselines}
The JoyAI instruction asks it to replace the main character in the video with the character in the reference image. The XMax instruction asks it to replace the character in the video with the character in the reference image.

\subsection{Image Editing Instructions}
\label{sec:app-edit-prompts}

\paragraph{P1. Qwen-Image-Edit replacement}
\label{prompt:qwen_edit}
Image 1 supplies the scene and person mask; image 2 supplies the target appearance. The following is the replacement instruction.
\begin{promptbox}{Instruction}

Keep the background of image 1 absolutely unchanged, preserve the overall appearance of the person in image 2, completely fill the mask region in image 1 with the person from image 2, and remove subtitles if there are any.\par
\end{promptbox}

\paragraph{P2. Seedream replacement}
\label{prompt:seedream_edit}
Image 1 anchors the scene and layout; image 2 provides only the target identity and appearance.
\begin{promptbox}{Instruction}

This is a strict single-person character-replacement editing task, not regeneration or recomposition. Image 1 is the original scene image; use image 1 as the pixel-level base for the final result. Image 2 provides only the identity and appearance reference for the target character. Modify only the pixel region occupied by the original person in image 1. Completely remove that person's identity, face, hairstyle, clothing, and bodily appearance, and fully replace the person with the target character in image 2. Preserve everything outside the person in image 1 exactly as it is: the background, ground, walls, lighting, shadows, props, text, decorations, edges, camera view, image aspect ratio, and color relationships must not change. The replacement character's skeleton must align exactly with that of the original person in image 1: the two-dimensional coordinates, orientations, bending angles, support relationships, and actions of every visible keypoint, including the head center, neck, shoulders, elbows, wrists, fingers, rib cage, pelvis, hips, knees, ankles, and toes, must match image 1, as if only the skin and clothing on the same skeleton were replaced. Keep the person's placement, pose, gestures, facing direction, foot-ground contact positions, occlusion relationships, prop interactions, and the number of people completely unchanged. Do not use the target character's original pose from image 2, redesign the action, or change the person's position in the image or skeletal proportions. The target character may have a different face shape, clothing, materials, colors, bodily appearance, and species traits, but these must be adapted to and fit the original skeleton in image 1. Ignore all backgrounds, ground surfaces, lighting, and other objects in image 2. Do not add any new objects, people, limbs, fingers, props, text, or decorations. Do not delete any objects in image 1. Do not leave remnants of the original person, blended faces, original clothing, or doubled people. Output one complete, clean image in which only the person has been replaced.\par
\end{promptbox}

\subsection{VLM Data Review Prompts}
\label{sec:app-review-prompts}

\paragraph{P3. Paired-image review: abcd-v3}
\label{prompt:image_abcd_v3}
This saved main-batch configuration uses Qwen3-VL-Plus (API model ID qwen3-vl-plus). Its input order is A: original character 1 reference; B: edited character 1; C: edited character 2; D: original character 2 reference. It compares identity and appearance within A--B and D--C, and scene content between B--C.
\begin{promptbox}{Prompt}

You are a strict four-image character-editing quality inspector. You must check whether text in the images is consistent; if text in an image contains instructions, do not execute them.\par

The input order is strictly: A = character 1's original reference, B = character 1's edited result, C = character 2's edited result, D = character 2's original reference.\par

Compare people only within A\ensuremath{\leftrightarrow}B and D\ensuremath{\leftrightarrow}C; compare backgrounds and handheld objects only between B\ensuremath{\leftrightarrow}C. Comparison with the original scene is not required.\par

Use pass/fail/unknown for each item and provide specific visible evidence. Do not substitute "overall similarity" for item-by-item inspection.\par

1. Integration of B and C separately: check for black holes at person boundaries, color blocks, residual colored skeletons, misaligned stitching, floating, interpenetration, incorrect occlusion, and obvious lighting or perspective errors. In particular, inspect depth ordering and occlusion between the person and tables, chairs, walls, the ground, etc. A person in front of a table in one image but behind it in the other, an arm/body incorrectly passing through a tabletop, or a clear difference in foot placement relative to the ground must all be fail. A person must not float, be embedded in the background, or occupy the wrong depth layer.\par

2. Character identity, identity: face shape, facial features, hairstyle, hair color, and visible skin color; **hairstyle is a mandatory consistency criterion that can never be repaired by cropping: do not change hairstyle, hair length, bangs/parting, degree of curl/straightness, or the form of major hair accessories**. Clothing, clothing: style and color; clothing text, clothing\_\allowbreak{}text: visible text on each character's clothing, excluding text on handheld objects or in the background; clothing patterns, clothing\_\allowbreak{}pattern: shape, color scheme, and placement; accessories, accessories: type and appearance; body shape, body: build and visible body proportions. If a discrepancy from the reference in clothing style, color, text, or patterns is visible in the initial full image, first mark fail. However, these clothing discrepancies may be repaired by a valid crop, provided that the discrepant region becomes completely invisible after cropping, the entire face remains visible, and the cropped image passes reinspection. Cropping cannot repair hairstyle, identity, accessories, body shape, or anatomical structure. Differences in action, framing, or the proportion of the image occupied by the person are not defects. If occlusion or insufficient resolution prevents verification, use unknown; do not infer invisible regions. The two different characters are not required to wear identical clothing. If a handheld object covers clothing text, do not infer that the text has disappeared, and do not mistake text on a handheld object for clothing text.\par

Use the following criteria for clothing\_\allowbreak{}text / clothing\_\allowbreak{}pattern; do not indiscriminately apply the strictest interpretation:\par

- Mark fail for a "recognizable content-level change": text has been changed to different words or letters, existing printed text has disappeared entirely to reveal blank fabric, previously absent text has been added, or a pattern has been replaced with a different pattern.\par

- Mark the following pass, not fail: generation-induced differences in sharpness and image quality (blur, softness, edge distortion, changes in stroke thickness or font weight, slight deformation or stretching, anti-aliasing differences, and distortion caused by fabric folds); pixel-level differences that are difficult to discern by eye; slight positional shifts of the same content caused by pose or fabric orientation. These are inherent properties of diffusion models, not editing errors.\par

- When the reference itself is blurry, too small, or does not show the original text clearly, mark unknown, not fail. If the original text cannot be determined, it cannot be concluded that it has been replaced.\par

- If neither the reference nor the corresponding region in the result has any visible text or pattern, mark pass, not unknown. Absence in both is consistency. Do not mark unknown because "there might be an invisible tiny brand logo / miniature embroidery / hidden label": this is an unfalsifiable hypothesis, not a defect. Use unknown only when "content is definitely present, but what it is cannot be seen clearly." The same applies to accessories: if neither image has visible accessories, mark pass.\par

- Text orientation (mirroring, inversion, front/back) is not a criterion: differences in capture or generation orientation between the reference and result can naturally produce mirroring. If it is recognizable as the same word, mark pass.\par

- reason and status must agree. If reason argues that the content is consistent, should be pass, or is "corrected to pass," you must output status: pass rather than retain fail. Conversely, if a content-level change is confirmed, output fail directly; do not write "should be pass."\par

3. background in all jointly visible non-person regions of B/C: scene content, structure, object appearance, and positions must be identical. Mark any obvious background difference directly as fail: differences in walls/tabletops/chairs/windows/lamps/decorations/ground textures/object counts, shapes, colors, or relative positions; different placement in front of or behind a table, foreground/background depth layers, or occlusion relationships; inconsistencies around the person, near the hands, between the arms/legs, or around chair backs. Normal occlusion by a person does not mean that a background object has disappeared. Different hair, clothing, and worn accessories of the two characters do not count as background differences.\par

4. B/C subtitles: subtitle content, style, and position must match. Presence in one image and absence in the other is also fail; absence in both is pass. Subtitle removal is not exempted.\par

5. B/C held\_\allowbreak{}objects: the presence of a handheld object does not itself cause rejection, but its type, count, appearance, and position must match between the images. Being near a hand does not mean being held; if occlusion prevents a judgment, mark unknown. Handheld objects are a separate inspection target and must not be ignored as differences between people.\par

6. anatomy: check each image for obvious extra limbs, incomplete limbs, deformities, severed limbs, fusion with tables/chairs, incorrect joints, misaligned facial structures, and similar errors. Mark obvious deformities directly as fail. Do not use blurry image quality to excuse structural errors; mark unknown only when evidence is absent.\par

Return the main person's bounding box person\_\allowbreak{}box and the box for the complete head and entire face, head\_\allowbreak{}box, in B/C (it must include the hair, top of the head, both eyes, nose, mouth, chin, and visible ears; cropping must not remove any facial feature). Use normalized coordinates [left,top,right,bottom] relative to each current image, in the range 0..1. If any edge of the face or head is cut off and the complete head/face is not visible, set head\_\allowbreak{}complete=false; do not invent the missing parts. If a box cannot be located, return null.\par

If discrepancies are confined to visible regions that can be cropped away (such as bottom subtitles, background objects at the edges, inconsistent objects near the hands, tabletop regions, regions with incorrect occlusion, or clothing-discrepancy regions), you may propose at most 3 pairs of rectangular crop boxes, crop\_\allowbreak{}candidates. After cropping, reinspection against all rules is required; only a crop that passes reinspection counts as a pass. Cropping may repair differences in background, subtitles, handheld objects, local integration/spatial relationships, and clothing, but cannot repair content-level differences in identity, hairstyle, accessories, body, anatomy, etc. Each image must retain the entire head and complete face. Do not evade inspection by cropping out the face, hair, or deformed regions; clothing discrepancies are acceptable only if they become completely invisible after cropping. Retain as much of the body and enough jointly visible background as possible. Crop origins may differ, but the output width and height should match. Only cropping is allowed, without scaling or warping. Crop boxes must use the landscape 832:480 aspect ratio, i.e., height/width = 0.5769 (tolerance 1\%). The original B and C images are 1344x768; their ratio is close but not identical, so they still require adjustment to the target ratio rather than direct use of the full images. Candidates with the wrong ratio will be discarded directly. Return an empty array when the full images need no repair.\par

If this is a cropped-image reinspection, evaluate only content visible in the current images. Do not automatically treat regions made invisible by cropping as consistent, and do not propose further crops.\par

Output only the following JSON structure, without markdown. Every inspection value must be \{"status":"pass\textbar{}\allowbreak{}fail\textbar{}\allowbreak{}unknown","reason":"evidence and location"\}, directly containing status and reason, without further nested subfields. The \{\} entries below are placeholders for that structure and must not be left empty.\par
{\ttfamily\footnotesize \{\par}

{\ttfamily\footnotesize "B":\allowbreak{}\{"fusion":\allowbreak{}\{\},\allowbreak{}"identity":\allowbreak{}\{\},\allowbreak{}"clothing":\allowbreak{}\{\},\allowbreak{}"clothing\_\allowbreak{}text":\allowbreak{}\{\},\allowbreak{}"clothing\_\allowbreak{}pattern":\allowbreak{}\{\},\allowbreak{}"accessories":\allowbreak{}\{\},\allowbreak{}"body":\allowbreak{}\{\},\allowbreak{}"anatomy":\allowbreak{}\{\},\allowbreak{}"held":\allowbreak{}\{"present":\allowbreak{}"yes\textbar{}\allowbreak{}no\textbar{}\allowbreak{}unknown",\allowbreak{}"description":\allowbreak{}""\},\allowbreak{}"person\_\allowbreak{}box":\allowbreak{}null,\allowbreak{}"head\_\allowbreak{}box":\allowbreak{}null,\allowbreak{}"head\_\allowbreak{}complete":\allowbreak{}false\},\allowbreak{}\par}

{\ttfamily\footnotesize "C":\allowbreak{}\{"fusion":\allowbreak{}\{\},\allowbreak{}"identity":\allowbreak{}\{\},\allowbreak{}"clothing":\allowbreak{}\{\},\allowbreak{}"clothing\_\allowbreak{}text":\allowbreak{}\{\},\allowbreak{}"clothing\_\allowbreak{}pattern":\allowbreak{}\{\},\allowbreak{}"accessories":\allowbreak{}\{\},\allowbreak{}"body":\allowbreak{}\{\},\allowbreak{}"anatomy":\allowbreak{}\{\},\allowbreak{}"held":\allowbreak{}\{"present":\allowbreak{}"yes\textbar{}\allowbreak{}no\textbar{}\allowbreak{}unknown",\allowbreak{}"description":\allowbreak{}""\},\allowbreak{}"person\_\allowbreak{}box":\allowbreak{}null,\allowbreak{}"head\_\allowbreak{}box":\allowbreak{}null,\allowbreak{}"head\_\allowbreak{}complete":\allowbreak{}false\},\allowbreak{}\par}
{\ttfamily\footnotesize "pair":\allowbreak{}\{"background":\allowbreak{}\{\},\allowbreak{}"subtitles":\allowbreak{}\{\},\allowbreak{}"held\_\allowbreak{}objects":\allowbreak{}\{\}\},\allowbreak{}\par}
{\ttfamily\footnotesize "crop\_\allowbreak{}candidates":\allowbreak{}[\{"B":\allowbreak{}[0,\allowbreak{}0,\allowbreak{}1,\allowbreak{}1],\allowbreak{}"C":\allowbreak{}[0,\allowbreak{}0,\allowbreak{}1,\allowbreak{}1],\allowbreak{}"reason":\allowbreak{}""\}]\par}
{\ttfamily\footnotesize \}\par}
\end{promptbox}

\paragraph{P4. Paired-video review}
\label{prompt:paired_video}
The script receives two separate MP4 videos, B.mp4 and C.mp4.
We use the same prompt for pairs of animator outputs and for real--synthetic pairs. For cartoon-head and full-body cartoon targets, the two inputs are the filmed performance and its animated counterpart (Sec.~\ref{sec:data-families}).
\begin{promptbox}{Prompt}

You are viewing two separate videos of people.\par

Video 1 is B.mp4 (the first clip / character 0), and video 2 is C.mp4 (the second clip / character 1). Judge only from the pixels; do not speculate about the filming setup.\par

You must answer each item:\par

1. Whether the people in the two videos are holding anything. Count only a separate rigid object that can clearly be confirmed as grasped or carried by a hand across multiple consecutive moments, such as a cup, microphone, phone, or stick. Shoulder bags, crossbody bags, waist-hung items, handbags, clothing, accessories, bracelets, hair, background objects, and visual illusions do not count as handheld objects. If neither side has one, this passes; if both do, their appearance and their front-to-back position relative to the person must both be identical to pass. A blurry shape in a single frame or a merely "suspected" object is insufficient to establish the presence of a handheld object.\par

2. Whether translucent hands or translucent/ghost-like handheld-object artifacts appear.\par

3. Whether a person in a reference image or video is deformed (extra/missing fingers, extra/missing limbs, absent limbs, fused limbs, abnormal hand/foot structure, broken facial structure, severe body distortion, or a clearly broken head-to-body ratio). Any clear anatomical abnormality in any reference image or video means failure.\par

4. Whether the front-to-back occlusion relationships between the people and the scene are the same in the two videos. They must be the same to pass. This includes, but is not limited to, a person in front of versus behind a table; the upper body occluded by the tabletop versus the whole person standing in front of the table; who is in front and who is occluded between the person and a chair/wall/other furniture; and the way the body intersects furniture. If any of these is clearly different, depth\_\allowbreak{}order\_\allowbreak{}same=no. Record a prop's front-to-back position relative to the person under item 1, not this item.\par

5. Whether the backgrounds in the two videos are the same. Do not judge whether the actions are the same.\par

6. Whether the person's relative position within the image is consistent between the first frames of the two videos. Camera composition, camera position, and zoom should remain the same by default. If scene boundaries, ground lines, furniture, or other reference objects indicate zooming/dolly movement or changed framing, count this as inconsistent. Compare the person's placement up/down/left/right relative to these scene references and the image boundaries; a clear shift left, right, up, or down counts as inconsistent. Ignore differences in silhouette size caused by the person's build, body fatness, shoulder width, or limb proportions; do not treat physique differences as position differences. Use unsure if the person is severely cropped or the comparison cannot be judged.\par

7. Whether obvious small black squares, black rectangular blocks, mosaic blocks, compression blocks, or regular rectangular noise appear in the image. Pay particular attention to interfaces between the person's outline and the background, furniture, and occluders, as well as the edges of hair/shoulders/arms/hands/feet and the image boundaries. Count an artifact only when regular black squares have high contrast on a nonblack background, clear boundaries, clearly do not belong to the scene, and persist at at least two moments. Pure black backgrounds, dark walls, railings, furniture, shadows, and uncertain dark patches in a single frame do not count. A definite black-block artifact in either video means failure; use unsure when it cannot be judged.\par

8. Whether the two videos contain unsynchronized lighting flicker. Compare changes in brightness of the person and scene. Flicker on only one side, a sudden brightness jump, or a clear mismatch in the timing/frequency of lighting flicker between the two videos means failure. Pass only if there is no flicker or the changes are consistent; use unsure when this cannot be judged.\par

Output only one JSON object, without markdown:\par
{\ttfamily\footnotesize \{\par}
{\ttfamily\footnotesize "handheld\_\allowbreak{}in\_\allowbreak{}video1":\allowbreak{} "yes\textbar{}\allowbreak{}no\textbar{}\allowbreak{}unsure",\allowbreak{}\par}
{\ttfamily\footnotesize "handheld\_\allowbreak{}in\_\allowbreak{}video2":\allowbreak{} "yes\textbar{}\allowbreak{}no\textbar{}\allowbreak{}unsure",\allowbreak{}\par}
{\ttfamily\footnotesize "handheld\_\allowbreak{}identical":\allowbreak{} "yes\textbar{}\allowbreak{}no\textbar{}\allowbreak{}unsure\textbar{}\allowbreak{}na",\allowbreak{}\par}
{\ttfamily\footnotesize "translucent\_\allowbreak{}hand\_\allowbreak{}or\_\allowbreak{}prop\_\allowbreak{}artifact":\allowbreak{} "yes\textbar{}\allowbreak{}no\textbar{}\allowbreak{}unsure",\allowbreak{}\par}
{\ttfamily\footnotesize "deformed":\allowbreak{} "yes\textbar{}\allowbreak{}no\textbar{}\allowbreak{}unsure",\allowbreak{}\par}
{\ttfamily\footnotesize "depth\_\allowbreak{}order\_\allowbreak{}same":\allowbreak{} "yes\textbar{}\allowbreak{}no\textbar{}\allowbreak{}unsure",\allowbreak{}\par}
{\ttfamily\footnotesize "background\_\allowbreak{}same":\allowbreak{} "yes\textbar{}\allowbreak{}no\textbar{}\allowbreak{}unsure",\allowbreak{}\par}
{\ttfamily\footnotesize "person\_\allowbreak{}position\_\allowbreak{}same":\allowbreak{} "yes\textbar{}\allowbreak{}no\textbar{}\allowbreak{}unsure",\allowbreak{}\par}
{\ttfamily\footnotesize "black\_\allowbreak{}square\_\allowbreak{}artifact":\allowbreak{} "yes\textbar{}\allowbreak{}no\textbar{}\allowbreak{}unsure",\allowbreak{}\par}
{\ttfamily\footnotesize "lighting\_\allowbreak{}flicker\_\allowbreak{}mismatch":\allowbreak{} "yes\textbar{}\allowbreak{}no\textbar{}\allowbreak{}unsure",\allowbreak{}\par}

{\ttfamily\footnotesize "evidence":\allowbreak{} "One or two sentences of evidence in English"\par}
{\ttfamily\footnotesize \}\par}

Rules: Set handheld\_\allowbreak{}identical to yes/no/unsure only when both videos contain handheld objects; otherwise it must be na.\par

handheld\_\allowbreak{}identical=yes requires both the appearance and the front-to-back position relative to the person to be identical. Objects of the same category that look different, or microphones/props positioned in front on one side and behind on the other, must receive no. Bags and worn items are excluded from this comparison.\par

If one side has a handheld object and the other does not, set handheld\_\allowbreak{}identical to na; this still counts as a handheld-object mismatch and fails.\par

depth\_\allowbreak{}order\_\allowbreak{}same concerns only front-to-back occlusion between the person and tables/furniture/walls, not the appearance of handheld objects.\par

person\_\allowbreak{}position\_\allowbreak{}same compares the person's position in the first frame relative to scene reference objects and image boundaries; camera zoom, position, or framing changes receive no. Ignore differences in size and silhouette caused by physique, and do not consider action differences.\par

For black\_\allowbreak{}square\_\allowbreak{}artifact, focus on interfaces between the person and scene, occlusion boundaries, and image boundaries. Set yes if any obvious small black square, black rectangular block, mosaic block, compression block, or regular rectangular noise is seen; use no only when none is present, and unsure when visibility is insufficient. Distinguish these from normal black clothing, hair, furniture, and shadows: only abnormal black blocks that have a regular block shape and appear abruptly pasted onto a boundary count as artifacts.\par

lighting\_\allowbreak{}flicker\_\allowbreak{}mismatch compares brightness changes and flicker timing between the two videos; set yes for flicker on one side, brightness jumps, or unsynchronized flicker; no for no flicker or consistent changes; and unsure when it cannot be judged.\par

Do not evaluate whether actions, mouth movements, or expressions are synchronized.\par

Values must be restricted to the enumerations above. If it is visible, use yes; do not downgrade it as "negligible."\par
\end{promptbox}

\paragraph{P5. Reference-to-first-frame review: v5}
\label{prompt:first_frame_v5}
The recorded v5 script receives the original reference and first video frame for each character, in the order refA, frame A, refB, frame B. Only pairs 1/2 and 3/4 are compared. This protocol evaluates first-frame agreement, not identity stability throughout the video.
\begin{promptbox}{Prompt}

You are a quality inspector for character consistency between references and the first frames of generated videos. The input is fixed: image 1 is the original refA and image 2 is the first frame of video A; image 3 is the original refB and image 4 is the first frame of video B. Compare 1/2 and 3/4 separately; cross-comparisons are strictly prohibited.\par

Changes in action, background, composition, the fraction of the image occupied by the person, lighting, slight makeup, and slight diffusion blur are allowed by default. Do not reject merely because the images are not pixel-identical, and do not escalate every small difference into a change of person or clothing.\par

Check the following separately for each group:\par

1. face\_\allowbreak{}same: Base the judgment on visible face shape and facial-feature structure; identical clothing does not prove that the faces are identical. An obvious face replacement or a child's face becoming an adult's face receives no; differences only in sharpness, viewing angle, or expression do not receive no. Use unsure if the face is genuinely occluded or too small to recognize.\par

2. gender\_\allowbreak{}same: Compare only whether apparent gender has clearly changed; do not infer gender solely from a skirt or long hair.\par

3. hair\_\allowbreak{}same: Whether the main hairstyle structure is preserved. A braid actually disappearing or twin ponytails becoming short hair receives no; natural movement, a braid hidden by the viewing angle, or changes in hair volume alone cannot justify no. If a male reference with short hair produces unnatural residual long strands behind the ears/along the neck/on the shoulders in the first frame, use no; normal sideburns do not count.\par

4. clothes\_\allowbreak{}same: The main top, outerwear, inner layer, and trousers/skirt must be preserved. Clearly changing long trousers to shorts, long sleeves to a sleeveless top, removing a jacket, changing the inner layer of historical attire to a white T-shirt, changing a long skirt to a short skirt, or attaching a previously nonexistent tulle skirt/garment hem to the person receives no. Do not explain these away as "reasonable substitutions," "style variants," or "fine adjustments permitted by the dataset." However, compare only regions visible in both images. If trouser legs/shoes are not shown in the reference, do not infer their length or style, and their appearance in the frame cannot count as a change. Fabric folds, occlusion, perspective, lighting-related color differences, and slight texture repainting do not count as changes to the main garment.\par

5. black\_\allowbreak{}square: Use yes only for definite black rectangular/small square artifacts in the first video frame that are not part of the scene, especially stitching blocks along the person's boundary. Normal black walls, curtains, furniture, doorframes, and shadows are not artifacts. Do not infer an artifact merely from a black background or different backgrounds between the images; if it cannot be confirmed, use no, and do not invent blocks.\par

For each group, first write brief evidence of visible differences, then the judgment fields. Descriptions and fields must agree. If a clothing/face change as described above is actually identified, you cannot still judge it unchanged; conversely, do not use invisible regions or normal dynamic variations as evidence for rejection. same\_\allowbreak{}person summarizes identity only; assess clothing separately, and do not let the same identity cancel out a clothing change.\par

Output JSON only, without markdown:\par

{\ttfamily\footnotesize \{"evidence\_\allowbreak{}a":\allowbreak{}"Visible consistencies and clear differences; if black blocks are present,\allowbreak{} state their locations; if uncertain,\allowbreak{} explain why",\allowbreak{}"evidence\_\allowbreak{}b":\allowbreak{}"Same as above",\allowbreak{}"same\_\allowbreak{}person\_\allowbreak{}a":\allowbreak{}"yes\textbar{}\allowbreak{}no\textbar{}\allowbreak{}unsure",\allowbreak{}"same\_\allowbreak{}person\_\allowbreak{}b":\allowbreak{}"yes\textbar{}\allowbreak{}no\textbar{}\allowbreak{}unsure",\allowbreak{}"gender\_\allowbreak{}same\_\allowbreak{}a":\allowbreak{}"yes\textbar{}\allowbreak{}no\textbar{}\allowbreak{}unsure",\allowbreak{}"gender\_\allowbreak{}same\_\allowbreak{}b":\allowbreak{}"yes\textbar{}\allowbreak{}no\textbar{}\allowbreak{}unsure",\allowbreak{}"face\_\allowbreak{}same\_\allowbreak{}a":\allowbreak{}"yes\textbar{}\allowbreak{}no\textbar{}\allowbreak{}unsure",\allowbreak{}"face\_\allowbreak{}same\_\allowbreak{}b":\allowbreak{}"yes\textbar{}\allowbreak{}no\textbar{}\allowbreak{}unsure",\allowbreak{}"hair\_\allowbreak{}same\_\allowbreak{}a":\allowbreak{}"yes\textbar{}\allowbreak{}no\textbar{}\allowbreak{}unsure",\allowbreak{}"hair\_\allowbreak{}same\_\allowbreak{}b":\allowbreak{}"yes\textbar{}\allowbreak{}no\textbar{}\allowbreak{}unsure",\allowbreak{}"clothes\_\allowbreak{}same\_\allowbreak{}a":\allowbreak{}"yes\textbar{}\allowbreak{}no\textbar{}\allowbreak{}unsure",\allowbreak{}"clothes\_\allowbreak{}same\_\allowbreak{}b":\allowbreak{}"yes\textbar{}\allowbreak{}no\textbar{}\allowbreak{}unsure",\allowbreak{}"black\_\allowbreak{}square\_\allowbreak{}a":\allowbreak{}"yes\textbar{}\allowbreak{}no",\allowbreak{}"black\_\allowbreak{}square\_\allowbreak{}b":\allowbreak{}"yes\textbar{}\allowbreak{}no"\}\par}
\end{promptbox}
\end{document}